%% file: main.tex
\documentclass{c4ggroup}
\usepackage{amsmath,amssymb,amsthm,booktabs,graphicx,tikz}\usetikzlibrary{arrows.meta}
\usepackage{hyperref,url}
\usepackage{blog-callouts}
\usepackage{float}\usepackage{algorithm}\usepackage{algpseudocode}
\usepackage{needspace} \usepackage{flafter} \AddToHook{cmd/section/before}{\FloatBarrier} \AddToHook{cmd/subsection/before}{\FloatBarrier}
\usepackage{tabularx}\IfPackageLoadedTF{fontawesome}{}{\usepackage{fontawesome5}}
\newtcolorbox{blogquote}{enhanced,breakable,colback=teal!3,colframe=teal!50!black,boxrule=0pt,borderline west={2pt}{0pt}{teal!50!black},arc=0pt,left=9pt,right=9pt,top=7pt,bottom=7pt}
\hypersetup{pdftitle={Supercharging Visual Generation: Observations, Insights, and Recipes for Scaling Diffusion Reinforcement Learning}}

\newcommand{\E}{\mathbb{E}}

\newcommand{\Cov}{\operatorname{Cov}}

\usepackage{insight-presentation}
\title{Supercharging Visual Generation: Observations, Insights, and Recipes for Scaling Diffusion Reinforcement Learning}
\author[1,2,*]{Zhenglin Wan}
\author[2,*,\dagger]{Jiayu Chen}
\author[1,2]{Weijia Mao}
\author[1]{Pengfei Zhou}
\author[3]{Wangbo Zhao}
\author[2]{Fangyuan Kong}
\author[2]{Pengfei Wan}
\author[2]{Kun Gai}
\author[1,\dagger]{Yang You}
\affiliation[1]{National University of Singapore}
\affiliation[2]{KlingAI Research}
\affiliation[3]{The Hong Kong University of Science and Technology}

\checkdata[\faUsers\enspace Corresponding Authors]{Jiayu Chen (\href{mailto:jia768167535@gmail.com}{jia768167535@gmail.com}), Yang You (\href{mailto:yangyou@nus.edu.sg}{yangyou@nus.edu.sg})}
\checkdata[\faEnvelope\enspace Main Contact]{\href{mailto:vanzl@u.nus.edu}{vanzl@u.nus.edu}\qquad}
\checkdata[\faGithub\enspace GitHub]{\url{https://github.com/vanzll/DiffusionART}}
\checkdata[\faBook\enspace Blog]{\url{https://vanzll.github.io/blog/diffusion-rl/}}
\abstract{Reinforcement learning (RL) is emerging as a powerful way to push visual generation beyond the capabilities acquired through pretraining. Yet scaling diffusion RL remains challenging: training can be prohibitively inefficient, highly sensitive to hyperparameters, or unexpectedly unstable. Despite rapid algorithmic progress, a fundamental understanding of what makes diffusion RL efficient, stable, and scalable remains largely underexplored. In this work, we firstly provide an overview of existing paradigms, and then take a unified view of diffusion RL through the lens of policy optimization in continuous time and space. Starting from a series of counterintuitive experimental observations, we develop a common mental model that reveals the underlying mechanisms, fundamental limitations, and design trade-offs of three major diffusion RL paradigms: reverse-process, forward-process, and mixed forward--reverse RL. Guided by these insights, we formalize \textbf{Flow-GRPO-Fast} and introduce \textbf{DiffusionART-Flash}, demonstrating how training on substantially fewer timesteps can improve efficiency without sacrificing generation quality. We further distill our findings into practical recipes for algorithm design, hyperparameter tuning, and large-scale post-training, including the training recipe for MiniMax-H3. We hope this work will lay the groundwork for a more principled approach to designing and scaling diffusion RL algorithms, advancing both research and industrial applications in visual generation and beyond.}
\begin{document}
\maketitle
\setlength{\abovedisplayskip}{6pt plus 2pt minus 2pt}
\setlength{\belowdisplayskip}{6pt plus 2pt minus 2pt}
\setlength{\abovedisplayshortskip}{3pt plus 1pt minus 1pt}
\setlength{\belowdisplayshortskip}{4pt plus 1pt minus 1pt}
\setlength{\jot}{3pt}
\input{insight_main_en}
\bibliographystyle{iclr2027_conference}
\bibliography{insight_references}
\input{insight_appendix_en}
\end{document}

%% file: insight_main_en.tex
\section{Introduction}
\label{sec:introduction}

Diffusion RL aligns pretrained models with a reward model, enabling capabilities that pretraining alone does not teach~\citep{mao2025unirl}. Yet knowing which endpoint scores higher does not tell us how to improve denoising at each state. To bridge this gap, we view diffusion RL as policy optimization in continuous time and space: our mental model traces how each objective exerts a force on the velocity field, how parameters respond at each state, and how gradients compete across states. For black-box rewards, we study three paradigms: reverse-process RL (Flow-GRPO), forward-process RL (DiffusionNFT), and mixed approaches (DiffusionART). Counterintuitive experimental observations help us explain each paradigm and derive practical recipes.

Reverse-process RL (Reverse RL), such as Flow-GRPO~\citep{liu2025flowgrpo}, takes an \emph{RL-first} approach: it treats denoising as a Markov decision process (MDP) and reinforces every action with the same trajectory-level advantage. The resulting credit-assignment problem can slow learning, especially in video generation. The objective and our gradient probes reveal that timestep gradients compete, with late actions often dominating the update. Yet our value decomposition and trajectory-branching experiments suggest that late in denoising, reward reflects the inherited state more than the current action. This mismatch motivates \textbf{Flow-GRPO-Fast}: training on fewer, carefully selected high-noise timesteps can systematically improve credit assignment and learning efficiency while reducing compute. We formalize the method, identify when it fails, and give a recipe for choosing timesteps.

Forward-process RL (Forward RL), such as DiffusionNFT~\citep{zheng2025diffusionnft}, by contrast, takes a \emph{diffusion-first} approach. It borrows a familiar idea from pretraining: regress on endpoints under a reward-tilted distribution. Importance sampling connects this idea to NFT's objective but leaves three puzzles: why combine positive and negative branches, center rewards, and use an exponential moving average (EMA) for off-policy training? The key is a hidden self-consistency force in endpoint regression that can drive reward to collapse on its own. Our derivations and ablations show why the two branches and centering can leave a residual force, and how EMA stabilizes training by pulling the model toward the old policy. This restoration distinguishes off-policy from on-policy updates here. Understanding when these mechanisms fail guides NFT practical tuning.

Building on this understanding of NFT, we turn to \textbf{DiffusionART}~\citep{wan2026diffusionart}, a mixed forward--reverse approach. We examine how its guidance removes the self-consistency force and why its restoration is adaptive, explaining why DiffusionART is simple but can train efficiently and stably without manual tuning. We also discuss the limitations of DiffusionART relative to DiffusionNFT and identify when each method is preferable. We then introduce and formalize \textbf{DiffusionART-Flash}, which accelerates the training stage by $25\times$ without sacrificing performance, and give a DiffusionART-Flash RL recipe for MiniMax-H3.

Finally, our mental model lets us compare forces contributed by different diffusion RL loss components. How strongly do parameters respond to a unit of output force at each state? How much survives aggregation across states? Two case studies show how comparing competing gradients helps us tune NFT's $\beta$ and the KL coefficient. We hope these insights and recipes, shared here and in \href{https://vanzll.github.io/blog/diffusion-rl/}{our blog}, benefit research and industrial applications in image and video generation, diffusion-based policies, and beyond. We summarize main takeaways below:

\begin{takeawaybox}\linespread{0.94}
\small
\noindent\textcolor[HTML]{255887}{\textbf{I. A mental model for continuous-space policy optimization}} (\S\ref{sec:forces}; \S\ref{sec:kl-tuning})
\begin{enumerate}[leftmargin=*,nosep]
\item \textbf{Signed MSE} gives continuous-space policies a common training API: the target supplies a force, not a destination. The force converts to gradient.
\item \textbf{Per-state gradient response} is the quantity that most clearly distinguishes the forces produced by different algorithms.
\item Forces and gradients are \textbf{vectors}: they add and can be decomposed to largely help analysis of algorithm behavior.
\item \textbf{Relative scale} governs how forces compete and determines the direction of the resultant force, which is key to affecting algorithmic behaviors.
\item To tune competing forces (such as KL term), compare \textbf{aggregate gradients}, not loss values.
\end{enumerate}
\smallskip\noindent\textcolor[HTML]{674598}{\textbf{II. Reverse RL: action credit and timestep selection}} (\S\ref{sec:credit}; \S\ref{sec:fast})
\begin{enumerate}[leftmargin=*,nosep,start=6]
\item The denoising MDP is special: the timestep gives us a \textbf{prior on the error of the prompt-group baseline}, which directly affects how accurately we assign credit.
\item Thanks to \textbf{parameter sharing}, training just a few timesteps can benefit all the others.
\item \textbf{Flow-GRPO-Fast} systematically improves efficiency by using this prior to train where action credit is clearer, giving reward-improving gradients a larger share of the aggregate gradient and spreading the gains across all timesteps through shared parameters.
\item Flow-GRPO-Fast is very sensitive to \textbf{training timestep selection}, especially in video tasks. The reward often fails to improve without manual tuning.
\end{enumerate}
\smallskip\noindent\textcolor[HTML]{A34723}{\textbf{III. Forward RL: endpoint regression, dual branches, and restoration}} (\S\ref{sec:forward-demystify}; \S\ref{sec:forward-explanation}; \S\ref{sec:two-update-ema})
\begin{enumerate}[leftmargin=*,nosep,start=10]
\item Forward RL combines the \textbf{pretraining loss} with \textbf{importance sampling} to fit a reward-tilted endpoint distribution.
\item This objective inevitably introduces a \textbf{forward--reverse consistency force} that alone can drive reward to collapse.
\item DiffusionNFT's two branches and reward centering help cancel this force \textbf{across samples}, but exact cancellation \textbf{at each state} is difficult because the state-specific importance sampling normalizer is hard to estimate.
\item Linear re-noising can create a \textbf{mismatch between the state distributions at training and inference}.
\item With the right loss, the fundamental difference between off-policy and on-policy RL in continuous space is \textbf{restoration}: a pull back toward the old policy.
\item Restoration can \textbf{stabilize training yet slow learning} by countering both dangerous and reward-improving gradients.
\end{enumerate}
\smallskip\noindent\textcolor[HTML]{086C62}{\textbf{IV. Mixed Forward-Reverse RL}} (\S\ref{sec:response}; \S\ref{sec:two-update-ema})
\begin{enumerate}[leftmargin=*,nosep,start=16]
\item DiffusionART \textbf{removes the consistency force before aggregation} at the cost of a conditional--marginal bias in its guidance.
\item Two updates per rollout can introduce restoration which is adaptive in both \textbf{per-state gradient response and drift}, substantially reducing the impact of this bias without having to tune EMA restoration strength.
\item \textbf{The further a model is away from forward consistency under linear re-noising, the more likely forward RL is to damage its existing capabilities.} Few-step distilled models are a particularly important example.
\end{enumerate}
\end{takeawaybox}

\section{Preliminaries and Literature Review: Two Routes from Reward to Learning}
\label{sec:preliminaries}
We use noise time $t$, decreasing from $1$ (noise) to $0$ (data), prompt $c$, and generation-direction velocity $v_\theta(x_t,t,c)$. Throughout, we treat the reward $R(x_0,c)$ as a black box and do not differentiate it. 

\subsection{Reverse-process RL: Flow-GRPO family}
\label{sec:reverse-preliminary}
Flow-GRPO~\citep{liu2025flowgrpo} casts denoising as an MDP with stochastic actions, group-relative advantages~\citep{shao2024deepseekmath}, and PPO clipping~\citep{schulman2017ppo}. To make PPO's likelihood ratios tractable, Flow-GRPO replaces deterministic ODE steps with stochastic transitions~\citep{song2021sde}.

\paragraph{From ODE to SDE.}
Write increasing generation time as $\tau=1-t$. Flow-GRPO converts the ODE into a reverse-process SDE:
\begin{equation}
\underbrace{\mathrm dx_\tau=v_\theta\,\mathrm d\tau}_{\text{ODE}}
\quad\longrightarrow\quad
\underbrace{\mathrm dx_\tau=\left[b_t v_\theta-\frac{\sigma_t^2}{2t}x_\tau\right]\mathrm d\tau+\sigma_t\,\mathrm dW_\tau}_{\text{SDE}},
\qquad b_t=1+\frac{\sigma_t^2(1-t)}{2t}.
\label{eq:ode-to-sde-preliminary}
\end{equation}
Here $v_\theta=v_\theta(x_\tau,t,c)$. The Wiener increment $\mathrm dW_\tau$ supplies fresh Gaussian noise at each step, enabling \textbf{random exploration}; $\sigma_t$ controls its strength. The score correction preserves the ODE marginal distribution at each intermediate timestep. Flow-GRPO chooses $\sigma_t=\eta\sqrt{t/(1-t)}$, with noise strength $\eta$; the stochastic formulas apply at interior times $0<t<1$.

For trajectory $i$ and position $k$, let $s_{i,k}=(x_{i,k},t_k,c)$, $a_{i,k}=x_{i,k+1}$ and $\delta_k=t_k-t_{k+1}>0$. With Euler--Maruyama discretization, we have the following action probability density and group-relative advantage:
\begin{equation}
\begin{aligned}
\mu_\theta(s_{i,k})&=x_{i,k}+\delta_k\left[b_{t_k}v_\theta(s_{i,k})-\frac{\sigma_{t_k}^2}{2t_k}x_{i,k}\right],\\
\pi_\theta(a\mid s_{i,k})&=\mathcal N\!\left(a;\mu_\theta(s_{i,k}),\sigma_{t_k}^2\delta_k I\right),
\qquad \widehat A_i=\frac{R_i-\overline R_c}{\operatorname{std}(R_{1:K})}.
\end{aligned}
\label{eq:grpo-preliminary}
\end{equation}
Thus the next latent is a Gaussian action, and every action in a trajectory receives the same terminal-reward advantage. With $\rho_{i,k}=\pi_\theta(a_{i,k}\mid s_{i,k})/\pi_{\rm old}(a_{i,k}\mid s_{i,k})$, the policy objective is
\begin{equation}
L_{\rm GRPO}=\E_{i,k}\!\left[-\min\!\left(\rho_{i,k}\widehat A_i,
\operatorname{clip}(\rho_{i,k},1-\varepsilon,1+\varepsilon)\widehat A_i\right)
+\lambda_{\rm KL}D_{\rm KL}(\pi_\theta(\cdot\mid s_{i,k})\|\pi_{\rm ref}(\cdot\mid s_{i,k}))\right].
\label{eq:grpo-loss}
\end{equation}
Training states lie on the sampled reverse trajectory; Appendix~\ref{app:reverse-objective} gives the score and weighting reductions.

\paragraph{Related reverse-process methods.}
DDPO~\citep{black2024ddpo} optimizes final image reward via policy gradients on denoising log probabilities. DanceGRPO~\citep{xue2025dancegrpo} scales group-relative updates to diffusion and rectified flow for images and videos. For finer feedback, DenseGRPO~\citep{deng2026densegrpo} estimates step-wise gains by ODE completion and adapts exploration noise per timestep. TempFlow-GRPO~\citep{he2025tempflow} branches trajectories for process feedback, weights updates by noise level, and groups trajectories by seed. TreeGRPO~\citep{ding2025treegrpo} shares prefixes and derives branch advantages from descendant rewards. Flow-DPPO~\citep{ping2026flowdppo} instead constrains updates by replacing ratio clipping with a mask based on the exact one-step KL between old and new policies.

\subsection{Forward-process RL: DiffusionNFT}
\label{sec:forward-preliminary}
DiffusionNFT~\citep{zheng2025diffusionnft} instead generates endpoints $x_0$, scores them, and draws fresh noise $\epsilon\sim\mathcal N(0,I)$ and time $t$. It trains at forward-noising state $x_t=(1-t)x_0+t\epsilon$ with flow-matching target $u=x_0-\epsilon$. Reward is mapped to goodness $r\in[0,1]$, with above-average samples above $0.5$. At this re-noised state, define the mirror outputs
\begin{equation}
v_+=v_{\rm old}+\beta(v_\theta-v_{\rm old}),\qquad
v_-=v_{\rm old}-\beta(v_\theta-v_{\rm old}),\qquad \beta>0.
\end{equation}
Its mirror-regression objective, written in our velocity convention, is
\begin{equation}
L_{\rm NFT}=\E\!\left[r\|v_+-u\|^2+(1-r)\|v_--u\|^2\right].
\label{eq:nft-loss}
\end{equation}
Old policy outputs and feedback are stop-gradient. An exponential moving average (EMA) updates the old policy. Unlike reverse RL, NFT trains on forward re-noised states rather than rollout states.

\paragraph{Related regression-based methods.}
AdvantageFlow~\citep{kveton2026advantageflow}, FlowAWR~\citep{fu2026flowawr}, DiffusionRFT~\citep{li2026diffusionrft}, and RAM~\citep{bergmeister2026ram} likewise score endpoints, re-noise them as in pretraining, and use rewards to guide regression. Their weighting schemes range from FlowAWR's advantage-weighted rectification to DiffusionRFT's sparsemax reward tilt. Section~\ref{sec:forward} uses DiffusionNFT as a representative to examine how these rewards shape updates at noisy states, while our analysis applies broadly to this family.

\section{Unified Mental Model Setup to Understand Diffusion RL}
\label{sec:forces}
\subsection{MSE loss is the core gradient interface of common diffusion RL algorithms}
Signed MSE loss provides a common training API: an algorithm specifies a weight $w_i$ and a target $v_{{\rm tgt},i}$ at each state $s_i$. Holding both fixed when differentiating, we define the output-space descent \textbf{force} by
\begin{equation}
\ell_i=\frac{w_i}{D}\|v_\theta(s_i)-v_{{\rm tgt},i}\|^2,
\qquad
f_i\equiv-\nabla_{v_\theta(s_i)}\ell_i
=\frac{2w_i}{D}\bigl(v_{{\rm tgt},i}-v_\theta(s_i)\bigr),
\label{eq:output-force}
\end{equation}
where $D$ is the output dimension. Positive $w_i$ supplies a ``pull'' gradient toward the target; negative $w_i$ supplies a ``push away'' gradient from it. For example, the objectives of Flow-GRPO and DiffusionNFT can be presented as: \[
\begin{aligned}
\text{Flow-GRPO:}\quad \ell^{\rm local}_{i,k}
&= \underbrace{A_i}_{\text{sets the sign}}\,w_k\,\bigl\|v_\theta-\underbrace{v^{\rm tgt}_{i,k}}_{\text{from the sampled action}}\bigr\|^2,\\[3pt]
\text{DiffusionNFT:}\quad \ell_{\rm NFT}
&= \beta^2\Bigl\|v_\theta-\underbrace{\Bigl[v_{\rm old}+\tfrac{2r-1}{\beta}(u-v_{\rm old})\Bigr]}_{\text{target shifted by goodness }r}\Bigr\|^2+C.
\end{aligned}
\]
For the Flow-GRPO gradient identity and the DiffusionNFT target, see Appendix Eqs.~\eqref{eq:app-grpo-signed-mse} and~\eqref{eq:app-nft-shifted-target}, respectively.
However, \textbf{calling $v_{{\rm tgt},i}$ a target does not mean fitting it is the ultimate fitting goal}: recall that flow-matching pretraining learns a conditional mean of many sample velocities, not individual sample targets~\citep{lipman2023flowmatching}. In diffusion RL, constructed MSE targets play only two roles: (1) they provide gradient directions intended to improve reward, and (2) the distance between the target and $v_{\theta}(s_i)$ defines the force strength at state $s_i$. We therefore analyze the force direction and strength at each state, rather than how closely every target is fitted.

\subsection{Force is a vector, and all vector operations apply}
The \textbf{forces} defined in the previous subsection can be added or decomposed without changing the training gradient since they are vectors in continuous space. At the same states and parameters, with $J_i=\partial v_\theta(s_i)/\partial\theta$,
\begin{equation}
\ell_i=\sum_b\ell_{b,i}
\quad\Longrightarrow\quad
f_i=\sum_b f_{b,i},
\qquad
-\nabla_\theta\ell_i=J_i^\top f_i=\sum_bJ_i^\top f_{b,i}.
\label{eq:force-linearity}
\end{equation}
This is an exact vector identity, not an approximation. It lets us separate what each loss component requests and then reconstruct their combined effect. Section~\ref{sec:forward} uses this decomposition to expose guidance and restoration in Forward-Process RL.

\subsection{Three quantities, two rates}\label{sec:three-quantities-two-rates}
A force reaches the update through two transformations:
\begin{equation}
\underbrace{f_i}_{\text{output force}}
\ \xrightarrow{\ J_i^\top\ }\
\underbrace{g_i=J_i^\top f_i}_{\text{per-state gradient}}
\ \xrightarrow{\ \text{average over states}\ }\
\underbrace{\overline g=\frac1N\sum_i g_i}_{\text{aggregate gradient}}.
\label{eq:three-layers}
\end{equation}
The three magnitudes are $F_i=\|f_i\|$, $P_i=\|g_i\|$, and $A=\|\overline g\|$. The first two belong to individual states; only the third aggregates their vectors. We define two rates:
\begin{equation}
\underbrace{\kappa_i=\frac{P_i}{F_i},\qquad
\overline\kappa=\frac1{|\mathcal I|}\sum_{i\in\mathcal I}\kappa_i}_{\text{per-state response and its mean}}
\qquad
\underbrace{\gamma=\frac{\|\sum_i g_i\|}{\sum_i\|g_i\|}}_{\text{aggregation retention}},
\label{eq:force-rates}
\end{equation}
where $\mathcal I=\{i:F_i>0\}$. Per-state response measures how strongly a state's output force translates into a parameter gradient. Aggregation retention measures how much survives averaging across states: aligned gradients reinforce one another, while opposing gradients cancel. 
We use these rates to locate the source of instability in forward-process RL. As Table~\ref{tab:forces} shows, Flow-GRPO, DiffusionNFT, and DiffusionART have similar aggregation retention but differ sharply in per-state response.

\begin{figure}[!htbp]
\centering
\includegraphics[width=.94\linewidth]{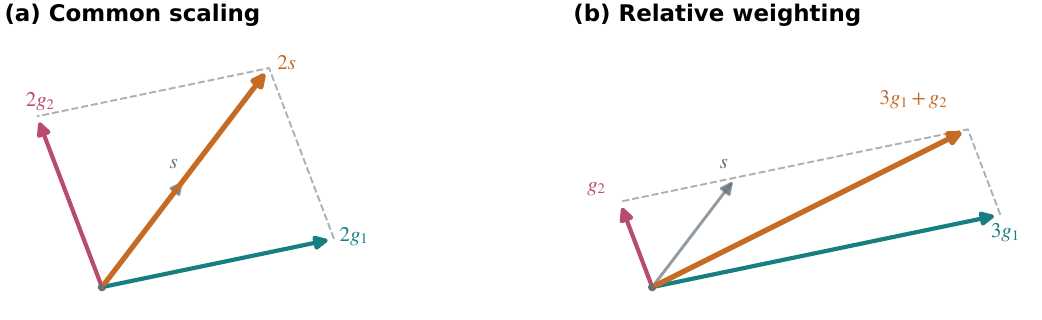}
\caption{\textbf{Global scaling preserves direction; relative weighting changes it.} Parameter gradients $g_1$ and $g_2$ sum to $s$. Scaling both by two gives $2s$; scaling only $g_1$ by three rotates the sum toward $g_1$. Dashed lines complete the vector sums.}
\label{fig:gradient-schematic}
\end{figure}

\paragraph{Relative scale matters more than global scale.}
By Eqs.~\eqref{eq:force-linearity} and~\eqref{eq:three-layers}, the aggregate gradient is a vector sum of components: over loss terms, $\overline g=\sum_b\overline g_b$ with $\overline g_b=N^{-1}\sum_iJ_i^\top f_{b,i}$, or likewise over groups of states, such as denoising timesteps, by splitting the sum over $i$. Multiplying all gradients by the same positive constant preserves their direction and has little effect on optimizers such as AdamW~\citep{kingma2017adam,loshchilov2019adamw} and Muon~\citep{jordan2024muon}, which are approximately invariant to this rescaling of the gradient history. Increasing just one component generally rotates the direction of resultant force before clipping or optimization (Figure~\ref{fig:gradient-schematic}). \textbf{What matters is the relative scale of the parameter gradients, not necessarily that of the losses or output forces.} Even an unchanged reward-improving gradient can be drowned out by many unrelated directions.

\begin{tcolorbox}[enhanced,colback=onblue!4,colframe=darkonblue,boxrule=0pt,borderline west={2pt}{0pt}{darkonblue},arc=0pt,left=8pt,right=8pt,top=5pt,bottom=5pt,before skip=7pt,after skip=7pt,title={Mental Model},colbacktitle=onblue!4,coltitle=darkonblue,fonttitle=\bfseries,attach title to upper={\par\smallskip}]
\begin{enumerate}[leftmargin=*,nosep]
\item MSE is the common training API for diffusion RL: the target provides a gradient, not an endpoint we aim to fit. \item Forces and gradients add as vectors, and all vector operations apply: their relative scales determine the direction of the sum (or mean). \item To trace an output force to the final gradient, examine per-state response and cross-state aggregation retention.
\end{enumerate}
\end{tcolorbox}

\section{Reverse RL: Which Actions Deserve the Computation?}
\label{sec:reverse}
Flow-GRPO~\citep{liu2025flowgrpo} gives every action along a denoising trajectory the same terminal-reward feedback. But do the timesteps that dominate the update also have the most influence on reward?

\subsection{Motivation: systematic mismatch between gradient weight and action credit}\label{sec:reverse-mismatch}
{\interlinepenalty=10000
Naive Flow-GRPO trains every timestep with the same $A_i=\widehat A_i$, but not with the same weight. At the old policy, before clipping activates, we can equivalently derive that the policy gradient has the following signed-MSE form, exposing the MSE loss as the core training API:\par}
\begin{equation}
\ell_{i,k}^{\rm local}=A_iw_k\|v_\theta(s_{i,k})-v_{i,k}^{\rm tgt}\|^2,
\quad w_k=\frac{\delta_kb_{t_k}^2}{2\sigma_{t_k}^2},
\quad b_t=1+\frac{\sigma_t^2(1-t)}{2t}.
\label{eq:reverse-local}
\end{equation}
The target is the velocity corresponding to the sampled action. Appendix~\ref{app:reverse-objective} derives the target. Equation~\eqref{eq:grpo-loss} gives the complete PPO loss.

For $\sigma_t=\alpha\sqrt{t/(1-t)}$, $b_t=1+\alpha^2/2$ is constant and $w_k\propto\delta_k(1-t_k)/t_k$. At equal step sizes, this favors low-noise actions. Advantage is therefore not the only relative weight.

\begin{figure}[!htbp]
\centering
\includegraphics[width=\linewidth]{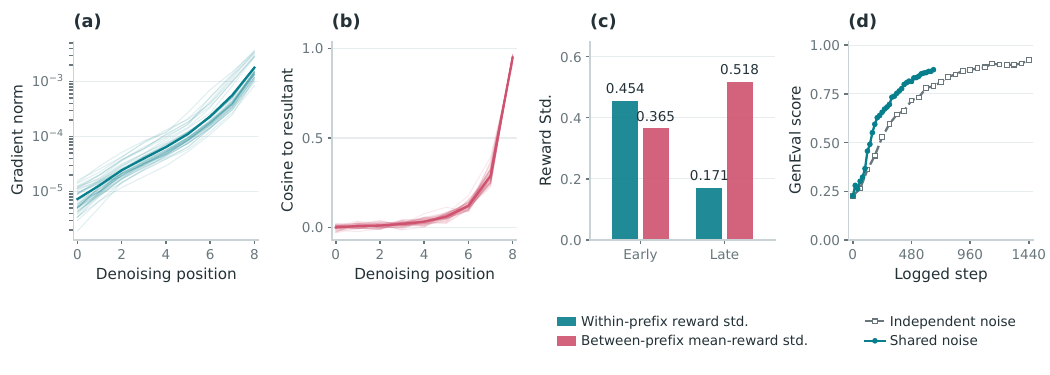}
\caption{\textbf{Low-noise steps dominate the aggregate gradient, whereas high-noise steps carry more reliable action credit.} (a,b) Gradient norms and cosine similarities with the aggregate gradient across denoising positions, from high to low noise. Low-noise positions have significantly larger gradient norms and cosine similarities with the aggregate gradient. (c) On GenEval, we fix each prefix, sample the action with SDE at step 1 or 8, and use ODE steps elsewhere. Later branching yields smaller within-prefix mean Std.\ and larger across-prefix Std.\ of means. (d) Shared initial noise improves the GenEval evaluation score.}
\label{fig:temporal-gradients}\label{fig:prefix}
\end{figure}

On the first microbatch, the mean cosine between adjacent timestep gradients is only $0.003$. Yet late, low-noise gradients $g_k$ are both larger and more closely aligned with the aggregate gradient $\overline g$ (Figure~\ref{fig:temporal-gradients}a,b). \textbf{Even when we train every timestep equally often, late steps dominate the update, drowning out noisier steps.} Do these actions also carry more reward credit?

\subsubsection{Structural prior of the denoising MDP: group advantages become less attributable to actions at late steps}
\label{sec:credit}
In general sequential decision-making, step index alone rarely predicts which action is pivotal. Diffusion denoising, however, is a unidirectional progression from global layout to local refinement: once an image or video is nearly formed, the next action has limited room to alter the terminal reward, yet group-based RL still credits it with the entire trajectory's score. Using state and action values, we make the resulting attribution bias explicit.
\paragraph{What bias does a group baseline introduce?}
For a fixed prompt $c$, let $Q_k(s,a)$ denote the expected terminal reward after taking action $a$ at state $s$ and continuing under the rollout policy, and let $V_k(s)=\E_{a\mid s}Q_k(s,a)$ denote the state value. An action's true incremental contribution is the local action advantage $A_{i,k}^{\rm local}=Q_k(s_{i,k},a_{i,k})-V_k(s_{i,k})$; before dividing by the group standard deviation, however, Flow-GRPO feeds the group-relative feedback $A_i^{\rm group}=R_i-b_G(c)$ (where $b_G(c)=\sum_jR_j/K$) into the local objective (Eq.~\eqref{eq:reverse-local}). This feedback decomposes into three terms:
\begin{equation}
A_i^{\rm group}
=\underbrace{Q_k(s_{i,k},a_{i,k})-V_k(s_{i,k})}_{A_{i,k}^{\rm local}:\ \text{action signal}}
+\underbrace{V_k(s_{i,k})-b_G(c)}_{\text{state-baseline mismatch}}
+\underbrace{R_i-Q_k(s_{i,k},a_{i,k})}_{\text{Monte Carlo noise}}.
\label{eq:credit-decomposition}
\end{equation}
Beyond the true action signal $A_{i,k}^{\rm local}$, $A_i^{\rm group}$ mixes in \textbf{state-baseline mismatch} from replacing the current state value with the group mean, plus zero-mean downstream \textbf{Monte Carlo noise}. At a fixed state $s_{i,k}$, the spread of the first term (effective signal) is characterized by $\operatorname{std}_{a\mid s_{i,k}}[A_{i,k}^{\rm local}]=\operatorname{std}_{a\mid s_{i,k}}[Q_k(s_{i,k},a)]$.
\par
For the second term, fix the $K$ states $\mathcal S_k=(s_{1,k},\ldots,s_{K,k})$ reached at step $k$ across trajectories of the same prompt, and independently resample their current actions and continuations. Writing $\overline V_k=K^{-1}\sum_jV_k(s_{j,k})$ for the within-group mean state value, $\E[R_i\mid\mathcal S_k,c]=V_k(s_{i,k})$ and $\E[A_{i,k}^{\rm local}\mid\mathcal S_k,c]=0$ yield the mean attribution bias and its mean square:
\begin{equation}
\begin{aligned}
\overline e_{i,k}&\equiv\E[A_i^{\rm group}-A_{i,k}^{\rm local}\mid\mathcal S_k,c]
=V_k(s_{i,k})-\overline V_k,\\
\frac1K\sum_i\overline e_{i,k}^{\,2}
&=\frac1K\sum_i\bigl(V_k(s_{i,k})-\overline V_k\bigr)^2
=\operatorname{Var}_{i\sim\mathrm{Unif}(1{:}K)}[V_k(s_{i,k})].
\end{aligned}
\label{eq:credit-state-variance}
\end{equation}
Taking the square root of Eq.~\eqref{eq:credit-state-variance} shows that the typical magnitude of within-group state-baseline mismatch $\overline e_{i,k}$ equals the standard deviation of state values across trajectories, $\sqrt{\operatorname{Var}_i[V_k(s_{i,k})]}$: \textbf{the more the states have already diverged at step $k$, the heavier the systematic bias mixed into the group advantage}.

\paragraph{Branching experiment and reversal of dominance.}
To cleanly compare how the first two terms evolve along denoising, in Figure~\ref{fig:prefix}(c) we fix multiple trajectory prefixes for the same prompt, resample multiple actions via SDE only at the branching step (step 1 or step 8), and complete all other steps with deterministic ODE, thereby eliminating the third term (downstream Monte Carlo noise) in Eq.~\eqref{eq:credit-decomposition} so that each branch's terminal score directly reflects the action value under the probe continuation. We then compare two metrics:
\begin{itemize}[leftmargin=*,nosep]
\item \textbf{Within-prefix mean Std.:} the standard deviation of terminal rewards across actions at a fixed state, averaged across prefixes. It measures the spread of the \textbf{action signal} in Eq.~\eqref{eq:credit-decomposition}.
\item \textbf{Across-prefix Std.\ of means:} the standard deviation of the mean reward across prefixes. Each prefix mean estimates $V_k(s_{i,k})$, so by Eq.~\eqref{eq:credit-state-variance} this measures how much \textbf{state-baseline mismatch} to expect.
\end{itemize}
From step 1 to step 8, within-prefix mean Std.\ drops from $0.454$ to $0.171$, while across-prefix Std.\ of means rises from $0.365$ to $0.518$. \textbf{Their relative dominance reverses:} early on, changing the action matters more; later, the inherited state matters more.
\par
The group advantage, which measures the value of \textbf{(state, action)}, is used to reinforce \textbf{action} alone. Late in denoising, an action may be rewarded simply for inheriting a good state, while an action that improves a poor state may still be penalized. What's worse, the large low-noise weights in Eq.~\eqref{eq:reverse-local} amplify these misassigned signals, letting them dominate the aggregate gradient.
\begin{paperinsight}{Gradient weight and action credit invert along denoising} In naive Flow-GRPO, late actions dominate the update, yet early actions often have more leverage over reward. Noise level thus gives us a prior for how well we assign credit using group-based advantage.
\end{paperinsight}

We discuss two potential ways to reduce state-baseline mismatch: learning a critic and sharing initial noise (Figure~\ref{fig:prefix}d) in Appendix~\ref{app:critic}.

\subsection{Understanding Flow-GRPO-Fast: mitigating the credit assignment issue via timestep selection}
\label{sec:fast}
Flow-GRPO-Fast ~\citep{liu2025flowgrpo} uses this noise prior to select where to train. We formalize it as follows: before rollout, choose $m$ distinct positions uniformly from the high-noise set $\mathcal H=\{k:t_{\min}\leq t_k<1\}$. Use stochastic transitions (SDE or CPS~\citep{wang2025cps}) only at these positions and ODE elsewhere~\citep[cf.][]{li2026mixgrpo}.
See Algorithm~\ref{alg:fast-window} in Appendix~\ref{app:reverse-objective} for one training iteration of Flow-GRPO-Fast.

\begin{figure}[!htbp]
\centering
\includegraphics[width=\linewidth]{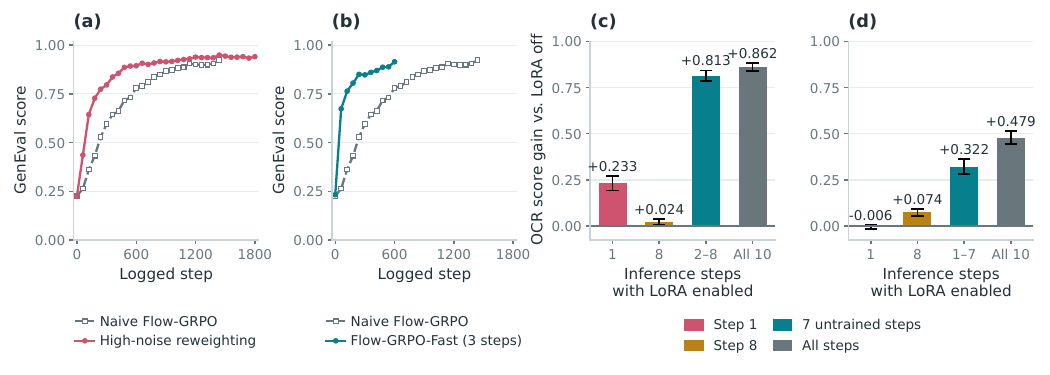}
\caption{\textbf{Select useful gradient sources; shared parameters can carry their benefits elsewhere.} (a) All-position training with reweighting. (b) An early three-step Flow-GRPO-Fast window versus naive Flow-GRPO. (c,d) After training LoRA only at step 1 or step 8, inference gates enable different positions. }
\label{fig:fast}\label{fig:gate}
\end{figure}

\textbf{Soft reweighting} favors high-noise steps by weighting each policy-loss term by the transition variance $w_k=\nu_k^2$ (Appendix~\ref{app:reverse-objective}, Eq.~\eqref{eq:denominator-recipe}). Flow-GRPO-Fast (Algorithm~\ref{alg:fast-window}) makes a \textbf{hard selection}: the other steps use deterministic ODE transitions and contribute no gradient. Updating only $m$ of $T$ steps cuts update-stage compute to roughly $m/T$ of the original cost.
\paragraph{Empirical takeaway: restoring gradient dominance to high-noise steps improves efficiency.}
With all timesteps trained, removing the variance denominator lets Flow-GRPO reach a GenEval~\citep{ghosh2023geneval} score above $0.90$ in roughly half as many logged steps as naive Flow-GRPO (Figure~\ref{fig:fast}a). Flow-GRPO-Fast uses \textbf{hard-window-selection} to train on just high-noise steps, reducing backward computation per rollout while still learning much faster than naive Flow-GRPO (Figure~\ref{fig:fast}b).

\subsubsection{Training position is not benefit position}
Figure~\ref{fig:fast}(b) raises a natural question: why does training only few timesteps significantly improves performance of full trajectory, which consists of many un-trained timesteps? The secret lies in \textbf{parameter sharing}. To test how shared parameters transfer gains across timesteps, we separate where we train from where we enable LoRA at inference (Figure~\ref{fig:gate}c,d).\par\noindent\textbf{Training.} We train two separate LoRA adapters~\citep{hu2021lora}, each shared across denoising steps. For one, we backpropagate only through step 1 (high noise); for the other, only through step 8 (low noise).\par\noindent\textbf{Inference.} We run all ten ODE steps. We disable LoRA at the trained step and enable it at seven untrained steps: steps 2--8 for the first adapter and steps 1--7 for the second. We compare this with enabling LoRA at the trained step alone, at all steps, or at none.\par

\FloatBarrier{}After training only at step 1, enabling LoRA only at steps 2--8 raises paired OCR reward from $0.064$ to $0.877$ (Figure~\ref{fig:gate}c,d), compared with just $0.296$ when enabling step 1 alone. Transfer also works in reverse: training only at step 8 and enabling only steps 1--7 raises reward to $0.386$. But with LoRA enabled throughout, training at step 1 yields a much larger gain than training at step 8 ($+0.862$ vs. $+0.479$), consistent with the difference in action credit in Section~\ref{sec:credit}.

\begin{paperinsight}{Training timesteps choose where gradients come from}
Train where action credit is most informative so that reward-improving directions dominate the aggregate gradient. Shared parameters can carry the gains even to timesteps we never train.\end{paperinsight}

\begin{tcolorbox}[enhanced,colback=recipeaccent!7,colframe=recipeaccent,boxrule=0pt,borderline west={2pt}{0pt}{recipeaccent},arc=0pt,left=8pt,right=8pt,top=5pt,bottom=5pt,before skip=7pt,after skip=7pt,title={Discussion and Practical Recipe},colbacktitle=recipeaccent!7,coltitle=recipeaccent,fonttitle=\bfseries,attach title to upper={\par\smallskip}]
Flow-GRPO-Fast is very sensitive to the training window selection, which is the core hyper-parameter controlling the credit assignment behavior. Especially for video tasks, a bad selection will result in poor efficiency of reward improvement. When adopting current reverse-RL methodology to fine-tune a diffusion foundation model, our recommended recipe is:
\begin{enumerate}[leftmargin=*,nosep]
\item Use Flow-GRPO-Fast instead of Flow-GRPO to significantly mitigate the credit-assignment issue. Carefully tune the high-noise timestep selection, especially for video RL.
\item Optionally use timestep-weighting to adjust the credit emphasis.
\end{enumerate}
\end{tcolorbox}
\textbf{Reflection}: why does ReFL~\citep{xu2023imagereward} favor low-noise steps instead? See Appendix~\ref{app:refl-window} for explanation.

\begin{paperquestion}{Can we obviate the need of tuning timestep selection?}
Flow-GRPO-Fast reduces training cost by focusing on timesteps where actions are more likely to affect the final reward, but choosing the timesteps still requires tuning, especially for video tasks. Can we estimate each action’s contribution to the final reward at scale, to avoid the need for heavy hyper-parameter tuning?
\end{paperquestion}

\section{Understanding Forward-Process RL}
\label{sec:forward}
In this section, we study forward-process RL (forward RL), such as DiffusionNFT~\citep{zheng2025diffusionnft}, examining how it learns and why it fails. We first reduce its seemingly complex objective to the basic idea. We then examine three puzzling choices---two branches, reward centering, and EMA---to uncover the limitations they try to address. Finally, we use this understanding to organize ways of overcoming these limitations, with DiffusionART as one possible approach~\citep{wan2026diffusionart}.
\subsection{Demystifying the essence of forward RL: endpoint-regression}
\label{sec:forward-demystify}
\paragraph{The basic idea: learn a reward-tilted distribution.}
Freeze the endpoint distribution $p_{\rm old}(x_0\mid c)$ generated by the old denoising policy. For now, let $R(x_0,c)\geq0$ be a fixed reward weight with positive mean $\bar R_c=\E_{p_{\rm old}}[R\mid c]$. Our target is to learn a desired tilted distribution:
\begin{equation}
p_+(x_0\mid c)=\frac{R(x_0,c)}{\bar R_c}\,p_{\rm old}(x_0\mid c).
\label{eq:positive-tilt}
\end{equation}
It gives more probability to better endpoints. If we could sample from $p_+$, we could treat those samples as a new training dataset and apply ordinary flow-matching pretraining: draw $x_0\sim p_+$, time $t$ and independent noise $\epsilon$, construct $s=((1-t)x_0+t\epsilon,t,c)$ under forward-linear-noising dynamics, and regress toward $u=x_0-\epsilon$. Let $Q_+$ denote the resulting joint distribution of these variables. In our generation-direction velocity convention, the ideal field and fitting objective are
\begin{equation}
\begin{aligned}
v_{\rm fwd}^+(s)&=\E_{Q_+}[u\mid s],\\
L_{\rm basic}(\theta)&=\E_{Q_+}\!\left[\tfrac12\|v_\theta(s)-u\|^2\right]
=\E_{s\sim Q_+}\!\left[\tfrac12\|v_\theta(s)-v_{\rm fwd}^+(s)\|^2\right]+\text{const}.
\end{aligned}
\label{eq:basic-forward-fitting}
\end{equation}
Thus sample-target regression fits the ideal field without explicitly computing it. Under ideal fitting and exact integration from noise to data, this field generates the reward-tilted endpoint distribution. However, the problem is that we can only sample from $p_{\rm old}$, and have no sampler of $p_+$.

\paragraph{Importance Sampling.}
 Let $Q_{\rm old}$ use the same re-noising procedure with old policy's endpoints, and write $\ell_\theta=\tfrac12\|v_\theta(s)-u\|^2$. Define $\bar R_c=\E_{Q_{\rm old}}[R\mid c]$ as prompt reward mean and $q(s)=\E_{Q_{\rm old}}[R\mid s]$ as state-conditional reward-mean under forward-noising dynamics. Then, the same importance-sampling identity gives:
\par\medskip\noindent
\begin{minipage}{\linewidth}
\begin{subequations}\label{eq:forward-interface}
\noindent\begin{minipage}[t]{.49\linewidth}
\small\centering\textbf{Fixed prompt $c$}
\begin{equation}
\begin{aligned}
L_{\rm basic}(\theta\mid c)
&=\E_{Q_+}[\ell_\theta\mid c]\\
&=\E_{Q_{\rm old}}\!\left[\frac{p_+(x_0\mid c)}{p_{\rm old}(x_0\mid c)}\ell_\theta\,\middle|\,c\right]\\
&=\E_{Q_{\rm old}}\!\left[\frac{R}{\bar R_c}\ell_\theta\,\middle|\,c\right]\\
&=\frac{1}{\bar R_c}\E_{Q_{\rm old}}[R\ell_\theta\mid c].
\end{aligned}
\label{eq:forward-interface-global}
\end{equation}
\par\raggedright
as we have, by the definition of the reward tilt,
\[
p_+(x_0\mid c)=\frac{R(x_0,c)}{\bar R_c}\,p_{\rm old}(x_0\mid c).
\]
\end{minipage}\hfill
\begin{minipage}[t]{.49\linewidth}
\small\centering\textbf{Fixed state $s=(x_t,t,c)$}
\begin{equation}
\begin{aligned}
L_{\rm basic}(\theta\mid s)
&=\E_{Q_+(\cdot\mid s)}[\ell_\theta]\\
&=\E_{Q_{\rm old}(\cdot\mid s)}\!\left[\frac{Q_+(x_0\mid s)}{Q_{\rm old}(x_0\mid s)}\ell_\theta\right]\\
&=\E_{Q_{\rm old}(\cdot\mid s)}\!\left[\frac{R}{q(s)}\ell_\theta\right]\\
&=\frac{1}{q(s)}\E_{Q_{\rm old}(\cdot\mid s)}[R\ell_\theta].
\end{aligned}
\label{eq:forward-interface-state}
\end{equation}
\par\raggedright
as conditioning the reward-tilted joint distribution on s gives:
\[
\begin{aligned}
Q_+(x_0\mid s)
&=\frac{R(x_0,c)\,Q_{\rm old}(x_0\mid s)}{\E_{Q_{\rm old}(\cdot\mid s)}[R]}\\
&=\frac{R(x_0,c)}{q(s)}\,Q_{\rm old}(x_0\mid s).
\end{aligned}
\]
\end{minipage}
\end{subequations}
\end{minipage}
\par\medskip

Conditioning on $s$ restricts attention to endpoints that could be linearly noised to this state: their mean reward is $q(s)$, not the prompt-wide mean $\bar R_c$. By Equation~\ref{eq:basic-forward-fitting}, the state-conditioned loss fits $v_{\rm fwd}^+(s)$. The training recipe becomes much more executable: generate an old endpoint, score it, re-noise it, and weight its MSE by $R$. In this way, we can get access to $q(s)$ times the desired fitting force:
\begin{equation}
    \E_{Q_{\rm old}(\cdot\mid s)}[R\ell_\theta]=q(s)\E_{Q_+(\cdot\mid s)}[\ell_\theta]
\end{equation}
\paragraph{What is DiffusionNFT's actual objective?}
DiffusionNFT makes three puzzling designs beyond the basic idea introduced above:\begin{enumerate}[leftmargin=*,nosep]\item Instead of using raw rewards, it maps rewards within each prompt group to a goodness score $r\in[0,1]$ centered near $0.5$.\item It introduces a complementary negative tilted distribution and adds a negative branch to the loss. Ideally, the two branches push the model in the same direction~\citep{zheng2025diffusionnft}.\item It maintains a \textbf{lagged old policy} to (1) generate $x_0$ used for forward-noising, and (2) use the interpolation of $v_\theta$ and the lagged $v_{\rm old}$ to regress $u$, rather than $v_\theta$ alone in Eq.~\ref{eq:basic-forward-fitting}.\end{enumerate}

\begin{figure}[!htbp]
\centering
\begin{minipage}[t]{.40\linewidth}\centering
\includegraphics[height=37mm,viewport=184 60 420 202,clip]{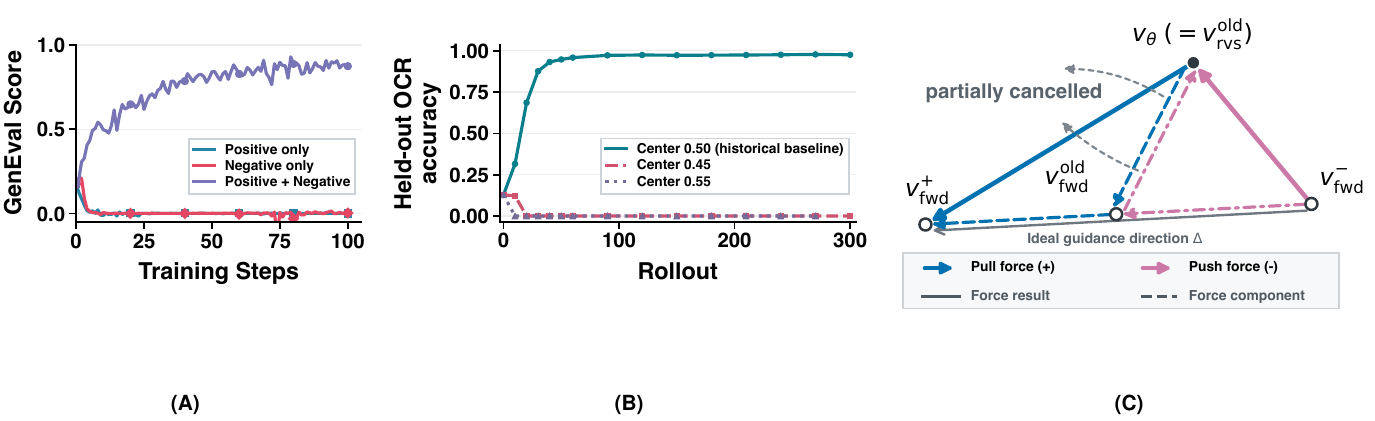}\\[2pt]
\small\textbf{(A) Goodness centering}
\end{minipage}\hfill
\begin{minipage}[t]{.30\linewidth}\centering
\includegraphics[height=37mm,viewport=0 60 177 202,clip]{blog_export/nft_branch_center_geometry_review_20261107.pdf}\\[2pt]
\small\textbf{(B) Negative branch}
\end{minipage}\hfill
\begin{minipage}[t]{.28\linewidth}\centering
\includegraphics[height=37mm]{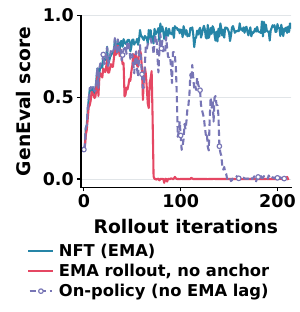}\\[2pt]
\small\textbf{(C) Old-output anchor}
\end{minipage}
\caption{\textbf{Three design choices determine whether learning survives.} \textbf{A:} held-out OCR improves with goodness centered at $0.50$, but collapses at $0.45$ and $0.55$. \textbf{B:} either branch alone fails while joint training improves train GenEval. \textbf{C:} NFT with EMA is compared with EMA rollouts without the old-output anchor and a pure on-policy run (no EMA lag); both alternatives collapse in train GenEval.}
\label{fig:branches}\label{fig:nft-center-balance}
\end{figure}

With $R$ replaced by $r$, we now have $q(s)=\E_{Q_{\rm old}}[r\mid s]$. The two tilted distributions are $p_+=rp_{\rm old}/\bar r_c$ and $p_-=(1-r)p_{\rm old}/(1-\bar r_c)$, where $\bar r_c=\E_{p_{\rm old}}[r\mid c]\in(0,1)$. The resulting NFT loss is:
\begin{equation}
\begin{aligned}
v_+&=v_{\rm old}+\beta(v_\theta-v_{\rm old}),\qquad
v_-=v_{\rm old}-\beta(v_\theta-v_{\rm old}),\\
\ell_{\rm NFT}&=r\|v_+-u\|^2+(1-r)\|v_--u\|^2.
\end{aligned}
\label{eq:nft-actual-comparison}
\end{equation}
Both branches use the same endpoint and re-noised state, and gradients flow only through $v_{\theta}$. An exponential moving average (EMA) maintains a lagged copy of the policy. Compared with the basic endpoint-regression objective, why these three choices?\begin{enumerate}\item Why center goodness at $0.5$? \item If fitting $p_+$ already favors better endpoints, why add a negative branch? \item Why must the old policy lag? More specifically, does the lagged policy function by generating $x_0$ for forward-noising, by appearing in the loss function, or both?
\end{enumerate}
\paragraph{Observation: Three small changes can break learning.}
Figure~\ref{fig:branches} summarizes the puzzles: shifting the goodness center, removing either branch, or modifying the old-output anchor can turn improvement into collapse. We next explain what each choice controls.
\suppressfloats[t]

\subsection{Understanding the three design choices}
\label{sec:forward-explanation}
\begin{figure}[!htbp]
\centering
\begin{minipage}[t]{.31\linewidth}\vspace{0pt}\centering
\includegraphics[width=\linewidth,height=40mm,keepaspectratio]{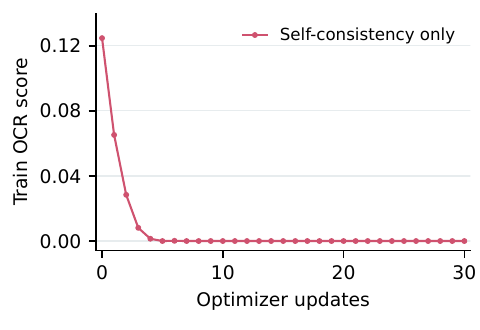}\\[2pt]
\small\textbf{(A) Reward-free self-fitting}
\end{minipage}\hfill
\begin{minipage}[t]{.40\linewidth}\vspace{0pt}\centering
\includegraphics[height=40mm,viewport=430 50 660 202,clip]{blog_export/nft_branch_center_geometry_review_20261107.pdf}\\[2pt]
\small\textbf{(B) Forward--reverse mismatch}
\end{minipage}\hfill
\begin{minipage}[t]{.25\linewidth}\vspace{0pt}\centering
\includegraphics[height=40mm,viewport=318 28 396 117,clip]{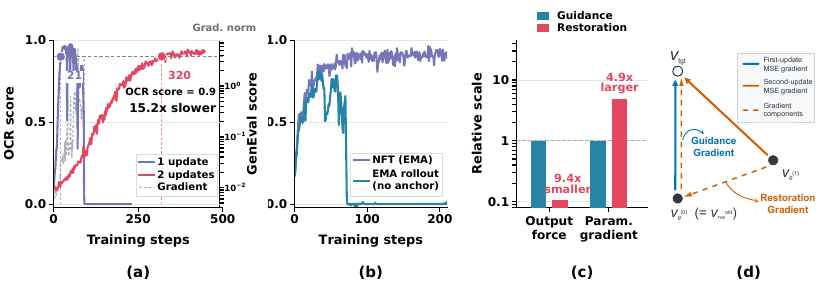}\\[2pt]
\small\textbf{(C) Restoration}
\end{minipage}
\caption{\textbf{From a preference-free fitting request to restoration.} \textbf{A:} only consistency force: train OCR falls from 0.125 to near zero within five updates. \textbf{B:} regression starts at the actual reverse field, not the ideal forward field, so each branch contains a consistency request. \textbf{C:} movement away from a frozen old output creates a restoring component. Arrows show force directions.}
\label{fig:forward-restoration-geometry}
\end{figure}

\paragraph{A hidden force in endpoint regression.}
We first analyze the on-policy setting ($v_{\theta}=v_{\rm old}$), without a lagged old policy. Go back to the basic idea in Equation~\ref{eq:basic-forward-fitting} and consider a simple test: set every reward weight to $R=1$. The tilted distribution is then just $p_{\rm old}$. We are fitting the model to its own samples, without preferring any endpoint over another. Should this leave the model unchanged? Surprisingly, reward collapses within five updates (Figure~\ref{fig:forward-restoration-geometry}A). 

\textbf{Analysis:} The endpoint distribution stays the same, but the regression target comes from a newly constructed forward process. Draw $x_0\sim p_{\rm old}$ and independent noise $\epsilon$, then form $x_t=(1-t)x_0+t\epsilon$. At state $s=(x_t,t,c)$, the ideal FM target is $v_f(s)=\E_{Q_{\rm old}}[u\mid s]$, where $u=x_0-\epsilon$. The model's reverse field $v_{\rm old}(s)$ need not equal this conditional mean. Consequently, even without reward preferences, ordinary FM regression supplies the conditional mean force
\begin{equation}
\left.\E\!\left[-\nabla_{v_\theta}\tfrac12\|v_\theta-u\|^2\mid s\right]\right|_{v_\theta=v_{\rm old}}
=\underbrace{v_f(s)-v_{\rm old}(s)}_{\Delta_{\rm fwd}(s):\ \text{forward--reverse consistency force}}.
\label{eq:reward-free-consistency}
\end{equation}
This is a "self-reflow" request: it moves the reverse velocity field toward the field induced by straight-line re-noising of the same endpoint distribution. 
\begin{paperinsight}{Endpoint regression also asks for dangerous self-reflow}
The basic endpoint-regression objective in forward-process RL contains a forward--reverse consistency force: it asks the model to perform self-reflow. With fewer samples and higher gradient variance during fine-tuning, this self-reflow can be dangerous. Even with no reward preference to learn, reward can collapse.
\end{paperinsight}

\paragraph{Why introduce a negative branch?}
NFT converts raw reward $R$ into sample goodness $r\in[0,1]$; here $q(s)=\E_{Q_{\rm old}}[r\mid s]$ denotes its conditional mean, and $C_{ru}(s)=\Cov_{Q_{\rm old}}(r,u\mid s)$ its conditional covariance with the velocity target. Let $Q_+$ and $Q_-$ use endpoint weights proportional to $r$ and $1-r$, respectively, followed by the same re-noising construction. At the same state $s$, $v_{\rm fwd}^{+}(s)$, $v_f(s)$, and $v_{\rm fwd}^{-}(s)$ are the conditional means of the velocity target $u$ when endpoints are drawn from $p^+$, $p_{\rm old}$, and $p^-$, respectively, and re-noised along the same forward path. Their ideal fields obey NFT's collinearity identity~\citep{zheng2025diffusionnft}, for $0<q(s)<1$:
\begin{equation}
q(v_{\rm fwd}^+-v_f)=(1-q)(v_f-v_{\rm fwd}^-)=C_{ru}.
\label{eq:collinearity}
\end{equation}
Appendix~\ref{app:nft-collinearity} derives this identity from the conditional importance weights. But the two branches act from $v_{\rm old}$, not from $v_f$. At $v_\theta=v_{\rm old}$, their mean forces, divided by the common factor $2\beta$, are
\begin{equation}
\begin{aligned}
\text{positive:}\quad q(v_{\rm fwd}^+-v_{\rm old})&=C_{ru}+q\Delta_{\rm fwd},\\
\text{negative:}\quad (1-q)(v_{\rm old}-v_{\rm fwd}^-)&=C_{ru}-(1-q)\Delta_{\rm fwd},\\
\text{positive + negative:}\quad \frac{\E[f\mid s]}{2\beta}
&=\underbrace{2C_{ru}}_{\text{reward covariance}}
+\underbrace{(2q-1)\Delta_{\rm fwd}}_{\text{remaining consistency}}.
\end{aligned}
\label{eq:consistency}
\end{equation}
\emph{The reward-improving gradients add; the consistency requests oppose each other.} This explains what the dual-branch design contributes beyond fitting good samples (Figure~\ref{fig:branches}B): trying to cancel the hidden harmful consistency force. However, \textbf{cancellation remains incomplete due to the normalizing factor of importance sampling} in Eq. \ref{eq:forward-interface-state}: the estimator (actual force) actually and inevitably retains the state-dependent mass factors $q(s)$ and $1-q(s)$ along with the desired endpoint-regression force, avoiding precise cancellation.

What does NFT actually compute for one sample? Its goodness $r$ is a conditionally unbiased estimate of $q(s)$: $\E[r\mid s]=q(s)$. Differentiating the two sample losses at the same anchor gives the actual force at each state:
\begin{equation}
\begin{aligned}
\left.\frac{f}{2\beta}\right|_{v_\theta=v_{\rm old}}
&=r(u-v_{\rm old})+(1-r)(v_{\rm old}-u)\\
&=(2r-1)(u-v_{\rm old})\\
&=\underbrace{(2r-1)(u-v_f)}_{\text{reward-improving: with mean }2C_{ru}}
+\underbrace{(2r-1)\Delta_{\rm fwd}}_{\text{consistency force: with mean }(2q-1)\Delta_{\rm fwd}}.
\end{aligned}
\label{eq:nft-sample-anchor-force}
\end{equation}
This is an exact sample-wise decomposition, but NFT need not compute the unknown $v_f$: it evaluates the equivalent expression $(2r-1)(u-v_{\rm old})$.
Taking the expectation recovers Equation~\ref{eq:consistency}. The geometry in Figure~\ref{fig:forward-restoration-geometry}B and this residual describe the same effect. 

\paragraph{Why center goodness at $0.5$?}
With group baseline $\bar R_c$ and positive scale $Z_c$, recall that NFT uses
\begin{equation}
r_i=\boxed{0.5}+\frac12\operatorname{clip}\!\left(\frac{R_i-\bar R_c}{Z_c},-1,1\right).
\label{eq:nft-center-balance}
\end{equation}
The center is 0.5. Figure~\ref{fig:branches}A shows that shifting the center to $0.45$ or $0.55$ results in reward collapses. The matched comparison in Table~\ref{tab:center-main} finds sensitivity even to a $0.01$ shift. A natural question arises: why must the center be 0.5? 

Shifting this center by $\delta$ leaves $C_{ru}$ unchanged but changes the consistency coefficient from $2q-1$ to $2q-1+2\delta$. Without additional clipping, the conditional mean force in Equation~\ref{eq:consistency} gains $2\delta\Delta_{\rm fwd}$ while the reward covariance stays unchanged. The observed collapse is consistent with this extra consistency force destabilizing training. 
\begin{paperinsight}{Dual branches can partially cancel the Self-reflow request}
Dual branches try to cancel the self-consistency force in the forward-process RL formulation. With both branches, the self-consistency force on sample $i$ has coefficient $2r_i-1$. When the goodness scores have group mean $0.5$, \textbf{these coefficients sum to zero}. This can partly cancel the harmful gradients, but the gradient vectors need not sum to zero just because their coefficients do: $\sum(2r_i-1)=0$ doesn't imply $\sum(2r_i-1)\Delta_{{\rm fwd},i}=0$. A further stabilizing mechanism is therefore needed.
\end{paperinsight}

\begin{table}[!htbp]
\centering\small
\begin{tabular}{lrrr}\toprule
Goodness center & $0.49$ & $0.50$ & $0.51$\\\midrule
Initial held-out OCR & .1286 & .1286 & .1286\\
Held-out OCR at rollout 240 & .0732 & .9758 & .0000\\
\bottomrule\end{tabular}
\caption{\textbf{A small center shift changes the outcome.} Matched SD3.5-Medium OCR runs keep training configuration fixed, only  changing the goodness center. Evaluation uses 1018 prompts and 40-step generation.}
\label{tab:center-main}
\end{table}

\paragraph{Why keep a lagged old-policy?}
\label{sec:restoration}
So far we have examined the on-policy setting, namely at $v_\theta=v_{\rm old}$. However, DiffusionNFT deliberately maintains a lagged EMA old policy $v_{\rm old}\neq v_{\theta}$. In this case, the exact loss and force decompositions show that the same objective also pulls $v_{\theta}$ back toward $v_{\rm old}$~\citep{wan2026diffusionart}. In Equation~\ref{eq:nft-actual-comparison}, hold $u$, $v_f$, $v_{\rm old}$ and goodness $r$ fixed, and collect terms independent of current parameters into $C$. We have: 
\par\noindent
\begin{minipage}[t]{.57\linewidth}
\small\centering\textbf{Loss decomposition}
\begin{equation}
\begin{aligned}
\ell_{\rm NFT}={}&\underbrace{\beta(2r-1)\!\left[\|v_\theta-u\|^2-\|v_\theta-v_f\|^2\right]}_{\ell_{\rm guidance}}\\
&+\underbrace{\beta(2r-1)\!\left[\|v_\theta-v_f\|^2-\|v_\theta-v_{\rm old}\|^2\right]}_{\ell_{\rm consistency}}\\
&+\underbrace{\beta^2\|v_\theta-v_{\rm old}\|^2}_{\ell_{\rm restoration}}+C.
\end{aligned}
\label{eq:nft-three-loss}
\end{equation}
\end{minipage}\hfill
\begin{minipage}[t]{.41\linewidth}
\small\centering\textbf{Force decomposition: $f=-\nabla_{v_\theta}\ell_{\rm NFT}$}
\begin{equation}
\begin{aligned}
f={}&\underbrace{2\beta(2r-1)(u-v_f)}_{\text{sample reward guidance}}\\
&+\underbrace{2\beta(2r-1)\Delta_{\rm fwd}}_{\text{signed consistency}}\\
&+\underbrace{2\beta^2(v_{\rm old}-v_\theta)}_{\text{restoration toward old}}.
\end{aligned}
\label{eq:nft-force}
\end{equation}
\end{minipage}
\par\medskip
Appendix~\ref{app:nft-three-force-proof} proves both identities. The force decomposition in Equation~\ref{eq:nft-force} gives a straightforward way to understand NFT-style forward-process RL. The first two terms recover the preceding analysis: reward-improving guidance, and the harmful consistency force. The new term is restoration: $2\beta^2(v_{\rm old}-v_\theta)$ always points toward old. Unlike the consistency force, its coefficient cannot change sign with reward. If the old policy's reward has not collapsed yet, the restoration force can always be regarded as a "safe force", and this force suppresses the effect of the dangerous consistency force via force/gradient competition mentioned in Section~\ref{sec:forces}.

Pure on-policy NFT starts its sole update at $v_\theta=v_{\rm old}$, so this restoring force is zero. EMA instead maintains a lagged reference across rollouts: it is not itself a force, but lets the restoring term remain active. Moreover, EMA restoration works through an old-policy anchor in the loss, not through old rollout data. Figure~\ref{fig:branches}C isolates this distinction by changing the restoring term while keeping old-generated samples. 

\begin{paperinsight}{Restoration is the fundamental distinction between On- and Off-policy strategies in Diffusion RL} For Diffusion RL algorithms with a positive-MSE loss API, an off-policy strategy activates a restoration gradient toward the old policy. The distinction from an on-policy update is therefore not only where samples came from, but whether the loss resists the model's own displacement. For DiffusionNFT, the restoration gradient competes with the residual of the consistency force gradient to stabilize training. \end{paperinsight} \paragraph{Discussion 1: Different Off-Policy strategies.} Using one rollout batch for multiple updates also creates the off-policy condition: the first update moves the current policy away from the frozen old anchor, so subsequent updates are off-policy and contain restoration force. Figure~\ref{fig:forward-restoration-geometry}C illustrates restoration in this scenario. Therefore, EMA is one way to maintain a restoring reference, not the only way. 

\paragraph{Discussion 2: Does Flow-GRPO also restore the old policy on later updates?} The same initial push can come from a negative MSE (Flow-GRPO) or a positive MSE toward a mirror target (NFT). After the first update, the former opposes restoration and can offset it across samples; the latter reinforces it. Thus the choice of MSE API form can change off-policy restoration behavior without changing the desired reward-improving gradient (this insight is explained in Appendix~\ref{app:restoration}).

Let's summarize our insights and see     \textbf{what remains unresolved?} \begin{enumerate}[leftmargin=*,nosep]\item The implicit forward--reverse consistency force alone can cause reward to collapse.\item The two branches and reward centering help partially cancel this force across samples, but do not guarantee cancellation at each state. If we knew the importance sampling normalizer $q(s)$ , we could multiply the positive and negative branches in Eq.~\eqref{eq:consistency} by $2(1-q)$ and $2q$, respectively. At $v_\theta=v_{\rm old}$, the consistency terms would then cancel exactly in expectation at each state, leaving $2C_{ru}$ unchanged. However, $q(s)$ is not easy to estimate at scale. \item NFT relies on restoration to counter the residual force. Too little restoration may fail to suppress dangerous gradients; too much can also suppress reward-improving gradients and slow learning.\item With EMA, we have to tune this balance by hand to suppress harmful gradients when they arise, limiting the scalability.\end{enumerate} This leaves us with two research questions: 
\begin{paperquestion}{}
\textbf{1. Can we remove the consistency force systematically and elegantly without introducing another bias?} DiffusionNFT retains a dangerous forward–reverse consistency force. Can we estimate this force without bias at each state, keeping the reward signal while canceling the consistency force in expectation? Or can we estimate just the scalar $q(s)$ at scale and reweight the two branches to achieve the same cancellation? If so, would stable training still require restoration? 
\par\smallskip
\textbf{2. If we do need restoration, can we make the restoration adaptive?} If we cannot remove the consistency force in an unbiased way and do need the restoration to stabilize training, can we instead use a better form of guidance together with adaptive restoration, avoiding the requirement of tuning guidance and restoration strength?
\end{paperquestion}
The first route's challenges lie in: estimating the ideal forward velocity field or $q(s)$ requires averaging over endpoints conditioned on the same linear-noised state. The next section examines how DiffusionART~\citep{wan2026diffusionart} follows the second direction.

\subsection{Understanding DiffusionART: how does it address the limitations of forward-process RL?}\label{sec:response} \textbf{DiffusionART in brief.} DiffusionART~\citep{wan2026diffusionart} is a simple and scalable algorithm that computes a prompt-group reward--endpoint covariance, normalizes it to unit RMS, and adds this shared guidance to each frozen, cached rollout velocity. It reuses a rollout batch for two updates to provide restoration: two disjoint minibatches share a frozen target on reverse-trajectory states. Compared with DiffusionNFT, ART mainly changes two components: (1) the form of guidance, especially its direction, and (2) the form of restoration. Appendix~\ref{app:art-flash} also introduces \textbf{DiffusionART-Flash}, which unlocks efficiency and stability in scalable diffusion RL without manual hyperparameter tuning.

\subsubsection{Guidance: where does on-policy NFT become unstable?}\label{sec:art-nft-guidance} The constant-reward self-reflow experiment (Figure~\ref{fig:forward-restoration-geometry}A) shows that the consistency force alone can drive reward to collapse. Returning to our three-quantity, two-rate mental model (Section~\ref{sec:three-quantities-two-rates}), where does the gradient spike in on-policy NFT?\par
\begin{figure}[!htbp]\centering\includegraphics[width=\linewidth]{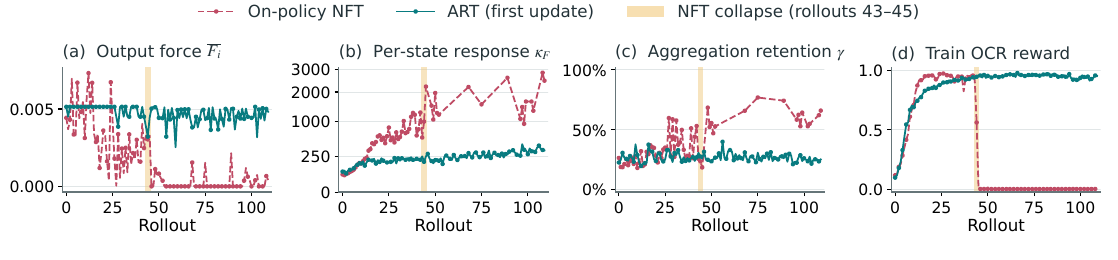}\caption{\textbf{Where does NFT guidance spike?} Shading marks rollouts 43--45, when NFT's train OCR collapses. Panel (b) shows the per-state responses in Eq.~\eqref{eq:force-rates}: $\kappa_F$. Panel (c) shows aggregation retention $\gamma$. }\label{fig:art-nft-compact}\end{figure}

 As OCR reward collapses, the mean per-state response of NFT guidance jumps from about 44 initially to 1,239 and 2,784 at rollouts 44 and 45, respectively. Aggregation retention shows no comparable jump (Figure~\ref{fig:art-nft-compact}b--d). The amplification thus occurs before aggregation, in how strongly individual states respond to guidance.\par What does this tell us about the two design choices in DiffusionART?\begin{enumerate}[leftmargin=*,nosep]\item \textbf{Can we avoid the dangerous guidance direction?} Together, Figures~\ref{fig:forward-restoration-geometry}A and~\ref{fig:art-nft-compact} suggest that the consistency force can become highly sensitive and drive a gradient spike. ART's reward--endpoint covariance removes this term by construction. The trade-off is a different bias: ART uses the prompt-level marginal covariance to approximate the posterior covariance conditioned on $x_t$. Despite this marginal--posterior gap, ART's per-state response rises only slightly over this period (Figure~\ref{fig:art-nft-compact}b), suggesting that this bias is easier to control.\item \textbf{Can restoration keep up when guidance spikes?} Manually tuning EMA in NFT means making restoration strong enough to counter the guidance gradient at the spike without slowing learning unnecessarily before it. This is precisely what motivates ART's adaptive restoration.\end{enumerate}

\FloatBarrier

\subsubsection{Restoration: why can ART tolerate a high response?}\label{sec:two-update-ema} 
\begin{figure}[!htbp]\centering\includegraphics[width=\linewidth]{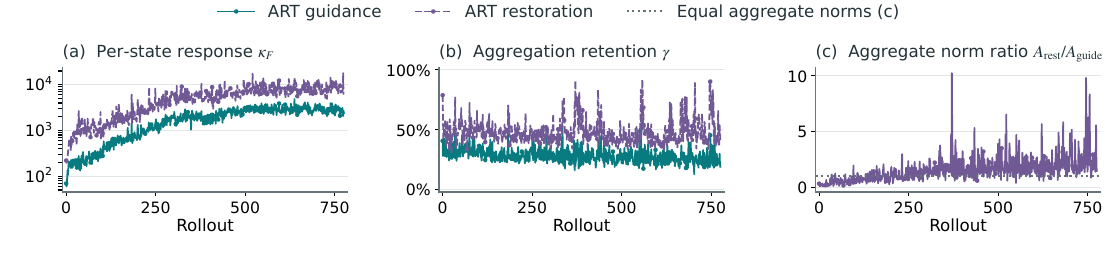}\caption{\textbf{Does restoration keep pace with ART guidance?} Each second-update window measures both forces on the same probe states. Panels (a,b) compare per-state response $\kappa_F$ and aggregation retention $\gamma$. In (c), a ratio above one means restoration has the larger aggregate gradient norm before Adam.}\label{fig:art-restoration-response}\end{figure}

EMA sets how far the old policy lags, manually controlling the restoration strength. In contrast, DiffusionART instead takes two updates per rollout: its restoration is adaptive in two ways:\begin{enumerate}[leftmargin=*,nosep]\item \textbf{Drift-adaptivity.} The restoring force $-d$ scales with the displacement the first update actually produced.\item \textbf{Response-adaptivity.} More importantly, as the per-state response to guidance grows, the per-state response to restoration can grow with it (Figure~\ref{fig:art-restoration-response}a).\end{enumerate} The distinction matters because a guidance gradient can spike even when its output force barely changes. We argue that \textbf{response-adaptivity} is critical to countering such spikes without sacrificing efficiency or having to tune restoration strength by hand. \par Why might restoration remain responsive as guidance becomes more sensitive? Guidance asks the model to make a change; restoration acts on the \textbf{direction} which aligns with the change that the model has just made. For a state in the second update, let $J_i$ be its velocity Jacobian. The first parameter update $\Delta\theta$ changes its velocity by $d_i\approx J_i\Delta\theta$, so its restoring force maps back to $-J_i^\top d_i\approx -J_i^\top J_i\Delta\theta$. Directions in which the first update moved the output most per unit parameter change are thus emphasized on the way back. 

\par

\par

\begin{paperinsight}{Adaptive restoration in DiffusionART}Together, drift-adaptivity and response-adaptivity eliminate the need to tune restoration strength manually.
\end{paperinsight}

\begin{tcolorbox}[enhanced,fontupper=\linespread{0.96}\small,colback=teal!5,colframe=teal!78!black,boxrule=0pt,borderline west={2pt}{0pt}{teal!78!black},arc=0pt,left=8pt,right=8pt,top=3pt,bottom=3pt,before skip=4pt,after skip=4pt,title={Discussion: Which approximation should we make? Comparing forward RL and mixed-forward-reverse RL},colbacktitle=teal!5,coltitle=teal!78!black,fonttitle=\bfseries,attach title to upper={\par\vspace{1pt}}]
Two methods shares similar spirit, but have different trade-offs.
\par\smallskip
{\renewcommand{\arraystretch}{1.12}\setlength{\tabcolsep}{4pt}\noindent
\begin{tabular*}{\linewidth}{@{\extracolsep{\fill}}lll@{}}
\toprule
& \textbf{DiffusionNFT} & \textbf{DiffusionART} \\
\midrule
Ideal guidance & State-conditional covariance & State-conditional covariance \\
Actual guidance & Local estimate + consistency force & Shared prompt-level covariance \\
Source of bias & Forward--reverse consistency gap & Global--local covariance gap \\
\bottomrule
\end{tabular*}\par}
\smallskip
\textbf{When does the choice matter?} We find ART's approximation easier to stabilize, though ART's bias can still slightly dilute the share of reward-improving gradient. Given the diffusion model's perfect forward-consistency, NFT's bias will be smaller than ART's global--local bias. However, fine-tuning process will naturally destroy forward-consistency. \textbf{The wider the forward–reverse gap, the greater the risk that forward-process RL methods like NFT will impair the model’s existing capabilities.}
\par\smallskip
\textbf{Case study: Few-step distillation can widen this gap.} Learning to replace several small steps with one large step \citep{frans2025shortcut} will naturally violate forward consistency, nor does forward consistency guarantee accurate large steps (Appendix~\ref{app:one-step-mean}). In our runs, NFT after distillation consistently hurt few-step generation. Our analysis: (1) Linear re-noising can give NFT a different $x_t$ distribution at training time than at inference, forming a training-inference distribution-mismatch, and (2) the residual consistency force can disrupt the model's few-step capabilities as it largely violates forward-consistency.

\end{tcolorbox}
\begin{tcolorbox}[enhanced,fontupper=\linespread{0.96}\small,colback=recipeaccent!7,colframe=recipeaccent,boxrule=0pt,borderline west={2pt}{0pt}{recipeaccent},arc=0pt,left=8pt,right=8pt,top=3pt,bottom=3pt,before skip=4pt,after skip=4pt,title={Practical Recipe},colbacktitle=recipeaccent!7,coltitle=recipeaccent,fonttitle=\bfseries,attach title to upper={\par\vspace{1pt}}]

\textbf{DiffusionNFT.}\par\noindent 1. Tune $\beta$ and the EMA lag together to balance the gradient contributions of guidance and restoration. \par\noindent 2. With one update per rollout, tune the lag carefully. With two updates, the second already provides restoration; in our experience, a small EMA lag usually suffices, though reward can rise more slowly early in training. \par\noindent 3. When the training order is flexible, we recommend applying NFT \textbf{only before few-step distillation}.\par\smallskip \textbf{DiffusionART.}\par\noindent 1. We recommend using DiffusionART-Flash (detailed in Appendix~\ref{app:art-flash}): keep the full rollout and randomly train on two steps with noise levels in $[0.95,1]$. Two benefits:\par\noindent (1) This significantly cuts update cost at comparable reward improvement. Even training only at $t=1$ gives similar learning speed and stability in our runs, but a slightly lower reward ceiling.\par\noindent (2) High noise also favors ART's shared covariance guidance: the prompt-level covariance better approximates its state-conditioned counterpart. \par\noindent 2. Engineering tricks: \par\noindent(1) Cache the velocity from the reverse-process rollout and reuse it for training to avoid another forward pass per state during the second update of the training stage. \par\noindent(2) Prompt number matters: when splitting one rollout batch into two minibatches, it is better to split by trajectories within each prompt, and preserve the prompt coverage of each minibatch.

\end{tcolorbox}

 \section{Case Studies: When Force Scales Become Consequential}
\label{sec:competition}
\begin{paperinsight}{When does the strength of a force matter?}
Recall our mental model. Two questions run through this paper: how strong is each force, and how do the forces compete? As we saw when discussing relative scale (Figure~\ref{fig:gradient-schematic}), \textbf{the strength of a force matters only when it competes with another force}. We use two cases from practice to illustrate this insight.

\end{paperinsight}
\subsection{Tuning the hyperparameter $\beta$ of DiffusionNFT}
\begin{figure}[!htbp]
\centering
\begin{minipage}[c]{.495\linewidth}\centering\includegraphics[width=\linewidth]{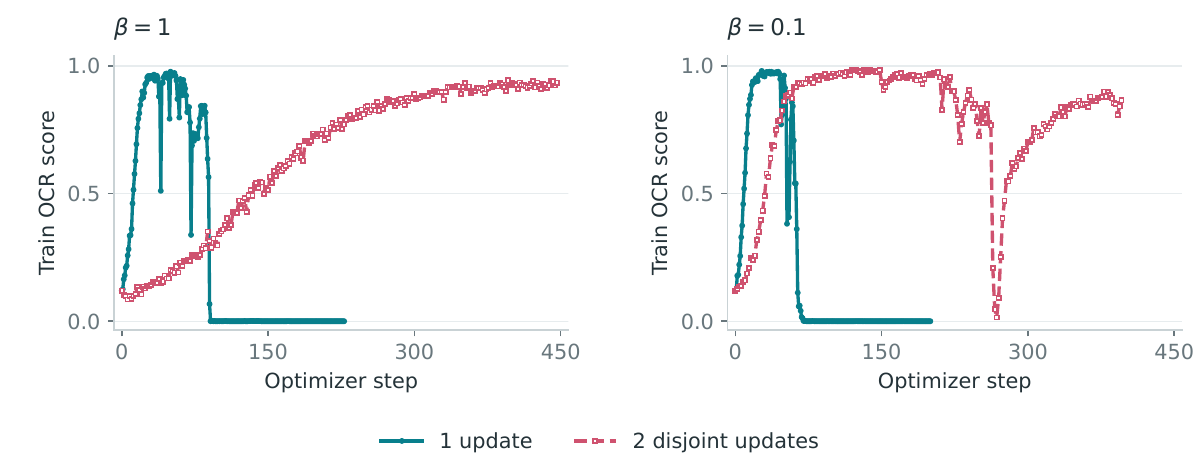}\par{\small\textbf{(a)} Reward over training}\end{minipage}\hfill
\begin{minipage}[c]{.495\linewidth}\centering\includegraphics[trim=8bp 29bp 186bp 5bp,clip,width=\linewidth]{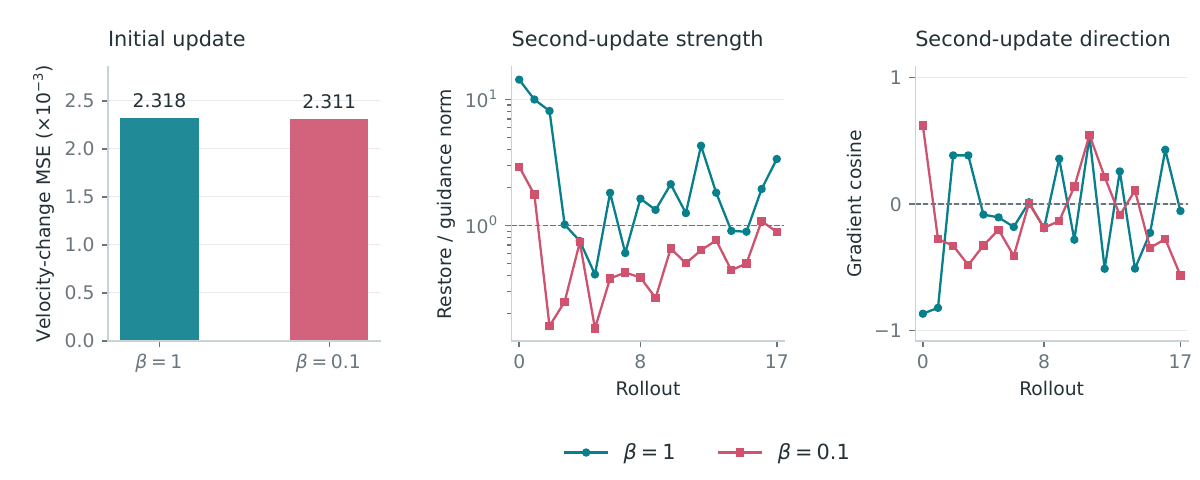}\par\includegraphics[trim=258bp 3bp 162bp 201bp,clip,width=.408\linewidth]{blog_export/force_competition_compact.pdf}\par{\small\textbf{(b)} First movement and second-update competition}\end{minipage}
\caption{\textbf{Changing $\beta$ has little effect until guidance competes with restoration.} (a) Train OCR versus optimizer step for one update (solid) and two disjoint updates (dashed) per rollout. (b) First-update velocity-change MSE (left) and second-update restoration/guidance gradient norm ratio (right).}\label{fig:beta}\label{fig:beta-competition-main}
\end{figure}

In DiffusionNFT, $\beta$ controls the scale of guidance. Consider a puzzling experiment: we turn off EMA, so restoration is present only if we take a second update. We vary $\beta$ in both settings (Figure~\ref{fig:beta}a). With one update, changing $\beta$ makes little difference to how fast reward rises. With two updates, it makes a large difference: reward rises much faster at $\beta=0.1$ than at $\beta=1$, but it is also less stable.

Why does the second update change the effect of $\beta$? Divide the force in Equation~\ref{eq:nft-force} by $2\beta^2$:
\begin{equation}
\frac{f}{2\beta^2}=\frac{2r-1}{\beta}(u-v_{\rm old})-(v_\theta-v_{\rm old}).
\label{eq:competition}
\end{equation}
At the first update, $v_\theta=v_{\rm old}$: there is no restoration. With guidance alone, changing its scale changes only the overall gradient scale, to which Adam is approximately insensitive. The first update therefore moves the model by nearly the same amount: at $\beta=1$ and $0.1$, respectively, the velocity-change MSE is $0.002318$ and $0.002311$ (Figure~\ref{fig:beta}b, left).

At the second update, guidance and restoration compete. Now $\beta$ sets their \emph{relative} scale: lowering $\beta$ from $1$ to $0.1$ reduces the restoration-to-guidance coefficient ratio tenfold. As expected, the ratio of the mean gradient norms decreases from $4.85$ to $0.78$ (Figure~\ref{fig:beta}b, right). Restoration is stronger than guidance at $\beta=1$ but weaker at $0.1$. This explains the differences in efficiency and stability between distinct $\beta$ values with two updates.

\subsection{How to tune the strength of KL regularization loss?}\label{sec:kl-tuning}

KL regularization is a choice orthogonal to the diffusion RL algorithm: the same reference penalty can be added to different policy losses. Those losses differ in both per-state response and aggregation retention, so the same output force need not produce the same aggregate parameter gradient. With only the policy force present, a common rescaling has little effect under AdamW. Adding a reference penalty changes the question: how large is its force relative to guidance, and how large are the gradients the two forces produce?

Our probe experiment in Table~\ref{tab:forces} approximately describes the difference of diverse forces in Diffusion RL pipeline. NFT guidance elicits about $11\times$ the per-state response of Flow-GRPO guidance, and ART guidance about $3\times$ that of NFT. Yet all three have similar gradient retention (approx. 25\% to 30\%). Restoration and reference MSE are more responsive still, and retain a somewhat larger fraction, around $40\%$. Appendix~\ref{app:response-curves} discusses why Flow-GRPO guidance elicits a much weaker per-state response than endpoint-based guidance; Appendix~\ref{app:anchor-response} explains why restoration and reference MSE can elicit a strong response.

What coefficient would put the reference-regularization and policy gradients on the same scale? Based on our calculation, we have $\lambda = 0.0379$ for Flow-GRPO, $\lambda = 1.62$ for DiffusionNFT, and $\lambda=5.81$ for DiffusionART. The contrast is clearest between these algorithms: their aggregation retention is similar; the difference arises mainly from drastically different per-state responses. These are offline norm matches for conceptual understanding, not recommended training coefficients.
\begin{table}[H] \centering\small\setlength{\tabcolsep}{5pt} \begin{tabular}{lrrrrr}\toprule Force / source &\(F\) &\(P\) &\(A\) &\textbf{\boldmath Response \(P/F\)}&\textbf{\boldmath Retention \(A/P\)}\\\midrule Flow-GRPO Policy Loss &0.863&3.29&0.978&\textbf{3.8}&\textbf{29.7\%}\\ NFT Policy Loss &4.08&169&41.7&\textbf{41.4}&\textbf{24.7\%}\\ DiffusionART Policy Loss &4.30&553&150&\textbf{128.6}&\textbf{27.1\%}\\ EMA restoration &0.765&107&39.8&\textbf{139.7}&\textbf{37.2\%}\\ Second-update restoration &0.567&78.2&32.7&\textbf{137.9}&\textbf{41.8\%}\\ Reference MSE &0.435&63.4&25.8&\textbf{145.6}&\textbf{40.6\%}\\\bottomrule \end{tabular} \caption{\textbf{Output magnitude does not rank parameter influence.} \(F,P,A\) are in \(10^{-3}\), using output L2 norms. This table only shows the general pattern, and different measuring conditions will result in different results.} \label{tab:forces} \end{table}

\begin{paperinsight}{\hypertarget{insight-match-gradients}{Match gradients, not loss values}}
Matching the KL and policy loss values misses where the two forces compete. Comparing loss values skips both per-state response and aggregation retention. To tune $\lambda$, compare aggregated gradient norm $\lambda A_{\rm ref}$ with $A_{\rm guidance}$.
\end{paperinsight}

\section{Conclusion}
\label{sec:recipes}
In this work, using high-dimensional visual generation as the analysis platform, we introduced a unified mental model for diffusion policy optimization that connects the forces on model outputs to the gradients that update the policy. Based on the mental model, we thoroughly investigate the spirit, advantages and limitations of different diffusion RL paradigms. Besides, we provide insights about some general components in diffusion RL, like off-policy strategy and KL hyper-parameter tuning. We hope these guide the deployment of diffusion RL to unlock the ceiling of visual generation models.

\label{page:main-end}

%% file: insight_appendix_en.tex
\appendix
\setcounter{topnumber}{3}
\setcounter{totalnumber}{5}
\clearpage
\section{Demystifying the objective of Flow-GRPO with the perspective of MSE loss}\label{app:reverse-objective}
Fix one sampled transition $(s_{i,k},a_{i,k})$. Flow-GRPO scores the next latent $a_{i,k}$, but its model predicts a velocity. To translate between the two, let $v^{\rm tgt}_{i,k}$ be the velocity that would put the transition mean exactly at $a_{i,k}$. At a fixed state, changing the velocity by $\Delta v$ shifts the mean by $\delta_k b_{t_k}\Delta v$, where $\delta_k$ is the step size and $b_t=1+\sigma_t^2(1-t)/(2t)$. Thus
\begin{equation}
 v^{\rm tgt}_{i,k}=v_{\rm old}(s_{i,k})+\frac{a_{i,k}-\mu_{\rm old}}{\delta_k b_{t_k}},\qquad
 \underbrace{a_{i,k}-\mu_\theta}_{\text{action error}}=\delta_k b_{t_k}\underbrace{\bigl(v^{\rm tgt}_{i,k}-v_\theta\bigr)}_{\text{velocity error}}.
\end{equation}
Substitute this identity into the Gaussian log density. With variance $\sigma_{t_k}^2\delta_k$ in each coordinate and $C$ independent of $\theta$, we get
\begin{equation}
\boxed{\displaystyle
-\log\pi_\theta(a_{i,k}\mid s_{i,k})
=\frac{\|a_{i,k}-\mu_\theta\|^2}{2\sigma_{t_k}^2\delta_k}+C
=\underbrace{\frac{\delta_k b_{t_k}^2}{2\sigma_{t_k}^2}}_{w_k}\,\|v_\theta-v^{\rm tgt}_{i,k}\|^2+C .}\label{eq:app-grpo-action-mse}
\end{equation}
The left side asks how likely the sampled action is; the right side measures how far the predicted velocity is from its target. \textbf{Increasing the likelihood of this action is exactly the same as moving the velocity toward this target.} The target comes from the sample, not from the reward.

\paragraph{Where does reward enter?} At the old policy, the PPO likelihood ratio is one and clipping is inactive. Its per-transition loss gradient is therefore
\begin{equation}
 -A_i\nabla_\theta\log\pi_\theta(a_{i,k}\mid s_{i,k})
 =\nabla_\theta\!\left[A_i w_k\|v_\theta-v^{\rm tgt}_{i,k}\|^2\right].\label{eq:app-grpo-signed-mse}
\end{equation}
Equation~\eqref{eq:app-grpo-action-mse} rewrites the Gaussian negative log density exactly. Equation~\eqref{eq:app-grpo-signed-mse}, by contrast, matches the PPO and signed-MSE gradients at the old policy, not the loss values. This is the first example in Section~3.1: positive advantage pulls toward the sampled target; negative advantage pushes away.

Under the noise schedule in Section~\ref{sec:reverse-preliminary}, $b_t$ is constant. For equal step sizes, the typical target distance before the update scales with $\sigma_{t_k}$, while $w_k\propto 1/\sigma_{t_k}^2$. For the signed loss above, the output-force magnitude is \[ \|f_{i,k}\|=2|A_i|\,\underbrace{w_k}_{\text{weight}}\,\underbrace{\|v_{\rm old}(s_{i,k})-v^{\rm tgt}_{i,k}\|}_{\text{target distance}}. \] For the same advantage, its typical size therefore scales with $1/\sigma_{t_k}$. At low noise, the target is closer, yet the pull or push is stronger for Naive Flow-GRPO.

\paragraph{Optional timestep reweighting.}
Keep the original transition log score $-\|a-\mu_\theta(s)\|^2/(2\nu_k^2)$ and its PPO ratio unchanged. Under the standard Flow-GRPO schedule, $\nu_k\propto\sqrt{t_k/(1-t_k)}$ at equal step sizes. At the old-policy anchor, the velocity-force magnitude scales as $|A_i|/\nu_k$, favoring low-noise positions.
Instead of modifying this denominator, multiply each clipped policy-loss term $\ell_{i,k}$ by an additional timestep weight (denoted here by $w_k$): $\ell_{i,k}^{\rm weighted}=w_k\ell_{i,k}$. The corresponding force scales as
\begin{equation}
\|f_{i,k}^{\rm weighted}\|\ \propto\ |A_i|\frac{w_k}{\nu_k}
=|A_i|\times
\begin{cases}
1/\nu_k,&w_k=1:\ \text{favor low noise},\\
1,&w_k=\nu_k:\ \text{cancel the noise-scale preference},\\
\nu_k,&w_k=\nu_k^2:\ \text{favor high noise}.
\end{cases}
\label{eq:denominator-recipe}
\end{equation}
Setting $w_k=\nu_k^2$ is equivalent to dropping the variance denominator in the Gaussian transition log-likelihood, shifting output forces toward high-noise steps.

\begingroup
\setlength{\intextsep}{5pt}
\setlength{\textfloatsep}{5pt}
\begin{algorithm}[H]
\caption{Flow-GRPO-Fast: one training iteration}\label{alg:fast-window}
\small
\begin{algorithmic}[1]
\Require High-noise positions $\mathcal H$, count $m\leq|\mathcal H|$, stochastic kernel SDE or CPS.
\State Freeze $\theta_{\rm old}\gets\theta$; sample $\mathcal W\subseteq\mathcal H$, $|\mathcal W|=m$, uniformly without replacement.
\State Sample a prompt $c$ and initialize $G$ trajectories at $t_0=1$. \hfill\textcolor{black!50}{\textbf{Rollout Stage}}
\For{$k=0,\ldots,T-1$, for each trajectory $i$}
\If{$k\in\mathcal W$}
\State Sample $a_{i,k}=x_{i,k+1}$ with the chosen stochastic kernel. Cache $s_{i,k}$, $a_{i,k}$ and the frozen old transition score.
\Else
\State Take an ODE step: $x_{i,k+1}\gets x_{i,k}+\delta_kv_{\rm old}(s_{i,k})$.
\EndIf
\EndFor
\State Score endpoints; compute prompt-group advantages $A_i$.
\Statex \leavevmode\leaders\hbox{\rule[0.5ex]{2pt}{0.3pt}\hskip2pt}\hfill\mbox{}
\State Compute $\rho_{i,k}=\exp[\log\pi_\theta(a_{i,k}\mid s_{i,k})-\log\pi_{\rm old}(a_{i,k}\mid s_{i,k})]$. \hfill\textcolor{black!50}{\textbf{Training Stage}}
\State Update $\theta$ only on the cached positions by minimizing
\Statex \hspace{\algorithmicindent}$\displaystyle -\frac{1}{Gm}\sum_{i=1}^{G}\sum_{k\in\mathcal W}\min\!\left(\rho_{i,k}A_i,\operatorname{clip}(\rho_{i,k},1-\epsilon,1+\epsilon)A_i\right).$
\end{algorithmic}
\end{algorithm}
\endgroup

\subsection{Why does ReFL train late in denoising?}\label{app:refl-window}
Flow-GRPO-Fast favors high-noise steps. In contrast, ReFL~\citep{xu2023imagereward}, which has access to a differentiable reward model, chooses the low-noise region for training. Does this contradict our analysis?

Flow-GRPO-Fast has only the final black-box score: it must infer which action helped earn it. ReFL instead picks a late step, predicts a clean image from that state, and \textbf{differentiates} its reward through the prediction. The gradient strictly tells us how to raise the score of that image locally; there is no credit assignment. On the other hand, at high noise the one-step prediction will be out-of-distribution, so its score is a poor guide. 

ReFL need not use the very last step. A last-step variant is used in \href{https://github.com/Tencent-Hunyuan/UniRL/blob/main/experimental/refl/examples/wan21_t2v_videoalign_refl.yaml}{UniRL's WAN recipe}, which differentiates only the last of 25 steps. Backpropagating through the full chain is also possible, but gradients can explode \citep{clark2024draft}. Nor does training late limit the benefit to late steps: with shared parameters, enabling a late-trained LoRA early in sampling also helped in the DRaFT gating experiment \citep[Figure~27]{clark2024draft}, much as in our own gating test (Figure~\ref{fig:gate}c,d).

\section{Two ways to reduce state-baseline mismatch}\label{app:critic}
\begin{figure}[!htbp]\centering\includegraphics[width=.9\linewidth]{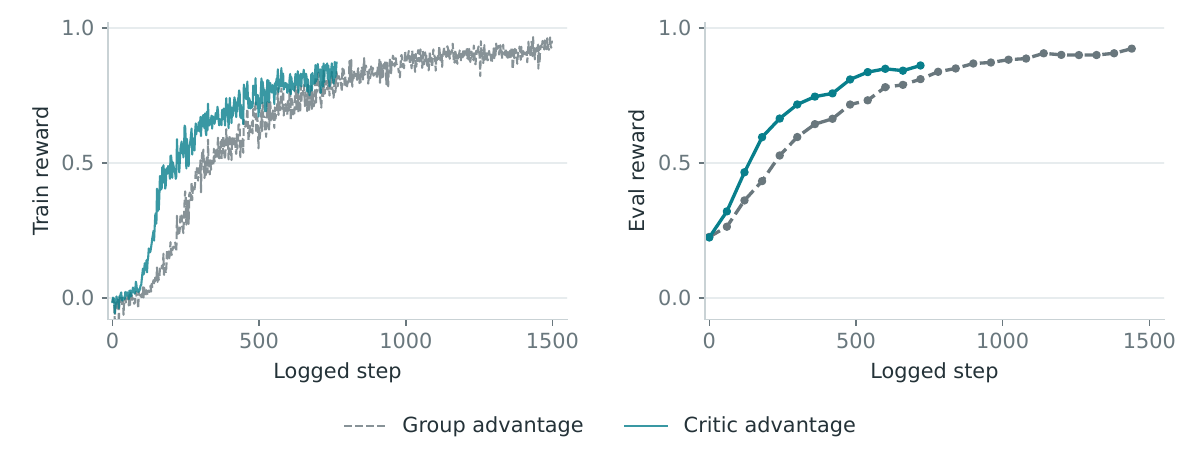}\caption{Train and evaluation GenEval reward with a learned state baseline versus a prompt-group baseline.}\label{fig:critic}\end{figure}

\textbf{Discussion:} Beyond using the noise prior to select training timesteps in Section~\ref{sec:fast}, Eq.~\eqref{eq:credit-state-variance} also points to two state-side ways to directly compress baseline mismatch:
\begin{itemize}
\item One possible approach is to learn the state value with a critic. Figure~\ref{fig:critic} shows that the critic recipe has better training efficiency compared with the group-based recipe. The additional critic also introduces training cost, leaving its efficiency as a direction for future research.
\item Initial noise creates state-value differences even before the first denoising action. Figure~\ref{fig:prefix}(d) compares shared and independent initial noise: at logged step 240, evaluation reward reaches $0.656$ versus $0.527$. Sharing noise within each prompt group controls this source of variation, making reward differences more attributable to subsequent actions. 
This is particularly relevant to video tasks, where our observations suggest larger initial-state value variation: by Eq.~\eqref{eq:credit-state-variance}, credit assignment can already suffer before denoising begins. We therefore recommend sharing initial noise within each video-GRPO prompt group, while resampling it across groups and iterations.
\end{itemize}

\paragraph{Does a learned state baseline help, compared with a group baseline?} Both runs use clipped PPO on SD3.5-M with GenEval, $G=24$, ten SDE steps, a learning rate of $3\times10^{-4}$, no external CFG, and no reference penalty. The critic uses $R_i-\widehat V_k(s_{i,k})$ instead of a prompt-group baseline. The value predictor  is co-trained with the policy, with a naive ranking loss. At logged step 240, evaluation reward reaches 0.664 with the critic recipe versus 0.527 with the group-based recipe (Figure~\ref{fig:critic}).

\section{Proofs of the NFT identities}\label{app:forward-theory}\label{app:nft-collinearity}\label{app:nft-three-force-proof} We start from the two branches of Eq.~\eqref{eq:nft-actual-comparison}. At a fixed state $s$, write $d=v_\theta-v_{\rm old}$ and $e=u-v_{\rm old}$. The two predictions are $v_{\rm old}+\beta d$ and $v_{\rm old}-\beta d$. Their goodness-weighted loss is \[ \ell_{\rm NFT}=r\|\beta d-e\|^2+(1-r)\|-\beta d-e\|^2. \] Throughout, expectations are conditional on $s$ under $Q_{\rm old}$ unless stated otherwise. Write $v_f=\E[u\mid s]$, $q=\E[r\mid s]$, $C_{ru}=\E[ru\mid s]-qv_f$, and $\Delta_{\rm fwd}=v_f-v_{\rm old}$.  \paragraph{1. The two branches share one reward covariance (Eqs.~\ref{eq:collinearity}--\ref{eq:consistency}).} For $0<q<1$, let $v_{\rm fwd}^{\pm}=\E_{Q_\pm}[u\mid s]$. We show that \[ q(v_{\rm fwd}^+-v_f)=(1-q)(v_f-v_{\rm fwd}^-)=C_{ru},\qquad \left.\frac{\E[f\mid s]}{2\beta}\right|_{d=0}=2C_{ru}+(2q-1)\Delta_{\rm fwd}. \] \emph{Proof.} The branches tilt the endpoint distribution by $r$ and $1-r$ and use the same forward noising kernel. Conditioning their joint laws on $s$ therefore gives, for any integrable $h$, \[ \E_{Q_+}[h\mid s]=\frac{\E[rh\mid s]}{q},\qquad \E_{Q_-}[h\mid s]=\frac{\E[(1-r)h\mid s]}{1-q}. \] Take $h=u-v_f$. Its old-policy conditional mean is zero, so $\E[rh\mid s]=C_{ru}$ and $\E[(1-r)h\mid s]=-C_{ru}$. This gives the first identity. At the anchor $d=0$, differentiating the two branch losses gives $f/(2\beta)=r(u-v_{\rm old})-(1-r)(u-v_{\rm old})$. Since $u-v_{\rm old}=(u-v_f)+\Delta_{\rm fwd}$, \[ \frac{\E[f\mid s]}{2\beta}=\underbrace{\E[(2r-1)(u-v_f)\mid s]}_{2C_{ru}}+\underbrace{\E[2r-1\mid s]}_{2q-1}\Delta_{\rm fwd}. \] This last identity also holds at $q=0$ or $1$: it uses only the old law, not the conditional mean of a branch with zero mass.\hfill$\square$  \paragraph{2. One NFT loss, two MSE forms.}
Fix one training sample at state $s$. Its goodness $r\in[0,1]$, flow-matching target $u=x_0-\epsilon$, and old-policy prediction $v_{\rm old}$ are held fixed. Write $w=2r-1$ and $e=u-v_{\rm old}$, with $\beta>0$. We prove two identities for the same loss. First, the single MSE target in \hyperref[eq:output-force]{Section~3.1} is the old prediction shifted by the sample's goodness:
\begin{equation}\ell_{\rm NFT}=\beta^2\Bigl\|v_\theta-\underbrace{\Bigl[v_{\rm old}+\tfrac{2r-1}{\beta}(u-v_{\rm old})\Bigr]}_{\text{target shifted by goodness}}\Bigr\|^2+C_{\rm tgt},\qquad C_{\rm tgt}=(1-w^2)\|e\|^2.\label{eq:app-nft-shifted-target}\end{equation}
Second, let $v_f=\E_{Q_{\rm old}}[u\mid s]$ be the mean target for old-policy endpoints re-noised to $s$, and let $\Delta_{\rm fwd}=v_f-v_{\rm old}$. The three-term loss of Eq.~\eqref{eq:nft-three-loss} is given below, with $C_{\rm split}=(1-\beta w)\|e\|^2$ independent of $v_\theta$:
\[\begin{aligned}\ell_{\rm NFT}={}&\underbrace{\beta w\bigl(\|v_\theta-u\|^2-\|v_\theta-v_f\|^2\bigr)}_{\text{reward guidance}}\\&+\underbrace{\beta w\bigl(\|v_\theta-v_f\|^2-\|v_\theta-v_{\rm old}\|^2\bigr)}_{\text{forward--reverse consistency}}+\underbrace{\beta^2\|v_\theta-v_{\rm old}\|^2}_{\text{restoration}}+C_{\rm split}.\end{aligned}\]
Their negative gradients with respect to $v_\theta$ are, in the same order,
\[f=\underbrace{2\beta w(u-v_f)}_{\text{reward guidance}}+\underbrace{2\beta w\Delta_{\rm fwd}}_{\text{forward--reverse consistency}}+\underbrace{2\beta^2(v_{\rm old}-v_\theta)}_{\text{restoration}}.\]
\emph{Proof.} Put $d=v_\theta-v_{\rm old}$. Expanding the two branches gives
\[\begin{aligned}\ell_{\rm NFT}&=r\|\beta d-e\|^2+(1-r)\|{-}\beta d-e\|^2\\ &=r\bigl(\beta^2\|d\|^2-2\beta\langle d,e\rangle+\|e\|^2\bigr)+(1-r)\bigl(\beta^2\|d\|^2+2\beta\langle d,e\rangle+\|e\|^2\bigr)\\ &=\beta^2\|d\|^2-2\beta w\langle d,e\rangle+\|e\|^2.\end{aligned}\]
Completing the square in the last line gives $\beta^2\|d-(w/\beta)e\|^2+(1-w^2)\|e\|^2$. Substituting $d=v_\theta-v_{\rm old}$ yields the single-target identity.
To see why three forces appear, first differentiate the expanded loss with respect to the current prediction:
\[
f=-\nabla_{v_\theta}\ell_{\rm NFT}=2\beta w(u-v_{\rm old})+2\beta^2(v_{\rm old}-v_\theta).
\]
The second term pulls the current prediction back to the old one. In the first term, separate what varies from sample to sample at $s$ from what is shared at that state:
\[
u-v_{\rm old}=\underbrace{(u-v_f)}_{\text{sample minus its conditional mean}}+\underbrace{(v_f-v_{\rm old})}_{\text{forward--reverse gap at }s}.
\]
The sample deviation has zero mean at $s$. Weighting it by $w=2r-1$ leaves only its covariance with goodness: $\E[2\beta w(u-v_f)\mid s]=4\beta\,\mathrm{Cov}(r,u\mid s)=4\beta C_{ru}$. This is why the first force estimates reward guidance. The remaining force, $2\beta w(v_f-v_{\rm old})$, acts on the forward--reverse gap.

To recover the same split in the loss, use $-2\langle d,e\rangle=\|d-e\|^2-\|d\|^2-\|e\|^2$ and $d-e=v_\theta-u$. Collecting terms gives
\begin{equation}\ell_{\rm NFT}=\beta w\|v_\theta-u\|^2+(\beta^2-\beta w)\|v_\theta-v_{\rm old}\|^2+C_{\rm split}.\label{eq:app-nft-signed-mse}\end{equation}
Adding and subtracting $\beta w\|v_\theta-v_f\|^2$ splits the difference between the MSEs to $u$ and to $v_{\rm old}$ at the same intermediate target $v_f$. This gives the stated three-term loss, including its constant.\hfill$\square$

\subsection{Intuitive understanding of why forward consistency can conflict with few-step generation: one Euler step from pure noise}\label{app:one-step-mean} Fix a prompt $c$. Draw an endpoint $x_0$ and, independently, fresh noise $\epsilon\sim\mathcal N(0,I)$. For the straight noising path $x_t=(1-t)x_0+t\epsilon$, the generation-direction target is $u=x_0-\epsilon$. At $t=1$, the state is just $\epsilon$: it tells us nothing about which endpoint it was paired with. The ideal forward velocity and the endpoint of a single full Euler step are therefore \[ v_{\rm fwd}^{\rm old}(\epsilon,1,c)=\E[x_0-\epsilon\mid\epsilon,c]=\E[x_0\mid c]-\epsilon,\qquad \widehat x_0=\epsilon+v_{\rm fwd}^{\rm old}(\epsilon,1,c)=\E[x_0\mid c]. \] Every seed lands at the same conditional mean, as illustrated by \citet[Figure~2]{frans2025shortcut}. A one-step student that generates diverse samples must instead learn a seed-dependent displacement $T(\epsilon,c)-\epsilon$, where $T(\epsilon,c)$ is the endpoint assigned to that seed.  \section{MSE loss type determines restorations}\label{app:restoration}\label{app:repulsion} 
\begin{figure}[!htbp] \centering \begin{minipage}{.32\linewidth}\centering\includegraphics[width=\linewidth]{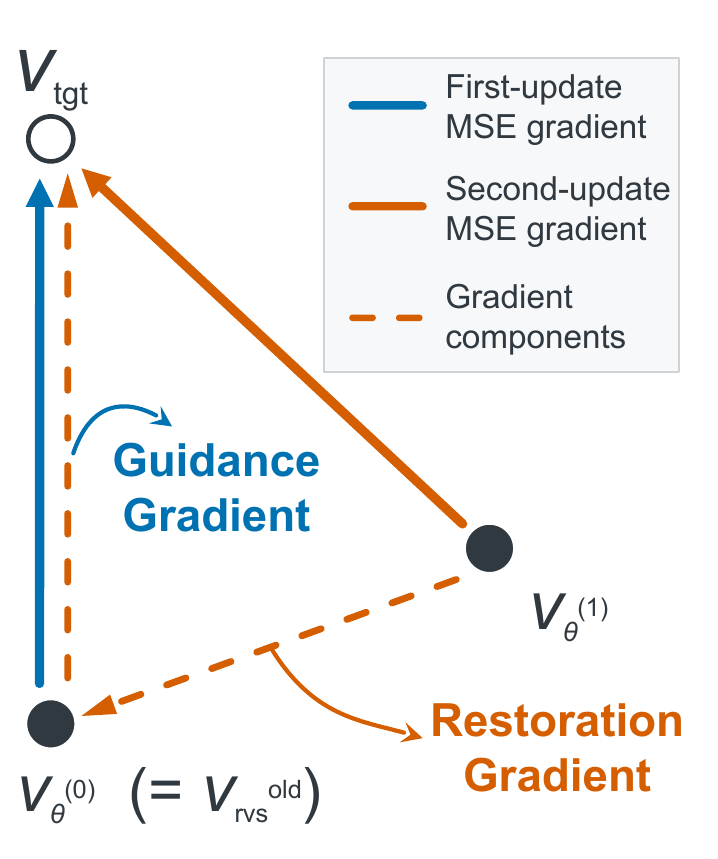}\end{minipage}\hspace{.04\linewidth} \begin{minipage}{.32\linewidth}\centering\includegraphics[width=\linewidth]{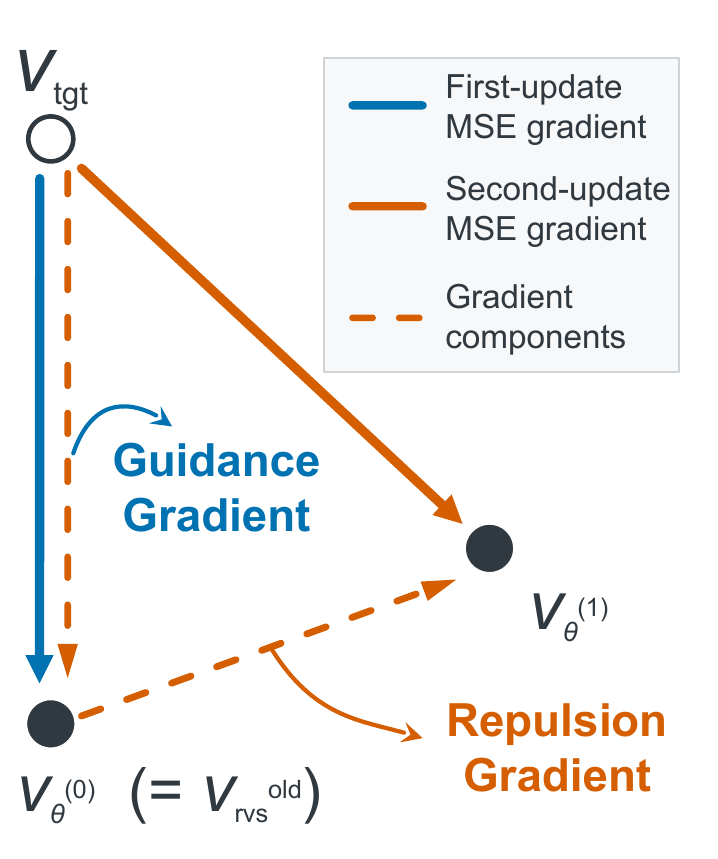}\end{minipage} \caption{\textbf{Restoration of positive-MSE and anti-restoration of negative-MSE on off-policy updates.} Left: positive MSE acquires a component toward the old policy. Right: negative MSE acquires a component away from the old policy.} \label{fig:insight-two-repulsions} \end{figure}

There are two ways to push a prediction away from a sample target $u$: minimize the negative MSE from $u$, or minimize the positive MSE from the mirror target $2v_{\rm old}-u$. Which one we use makes no difference to the first update (on-policy update), as the gradient directions are equivalent, but it changes the behavior of off-policy updates.  At a fixed state, write $e=u-v_{\rm old}$ and $d=v_\theta-v_{\rm old}$. With $\beta=1$ and $f=-\nabla_{v_\theta}\ell$, the two losses give \begin{align*} \ell_{\rm mirror}=\|v_\theta-(2v_{\rm old}-u)\|^2 &\quad\Longrightarrow\quad f_{\rm mirror}=-2e-2d,\\ \ell_{\rm repel}=-\|v_\theta-u\|^2 &\quad\Longrightarrow\quad f_{\rm repel}=-2e+2d. \end{align*} Both start at $-2e$. Once the model moves, the mirror loss adds a force opposite to that movement; the negative MSE adds a force along it (we called it "anti-restoration force"; Figure~\ref{fig:insight-two-repulsions}). This is why even NFT's negative branch contributes restoration. A signed MSE does not have this property: its displacement term changes sign with the loss weight. For algorithms like Flow-GRPO using signed MSE as a training API, it is likely that the restoration force and anti-restoration force largely cancel on cross-sample gradient aggregation, since the positive samples and negative samples are approximately balanced. For algorithms like DiffusionNFT and DiffusionART, which always use positive MSE, the restoration forces of the states will reinforce each other. 

\section{Why Do Some Output Forces Produce Larger Gradients Than Others}
\label{app:measurement} 

\subsection{Why is Flow-GRPO's per-state response so low, compared with endpoint-regression methods?}\label{app:response-curves} 

Table~\ref{tab:forces} shows a larger difference of per-state response between Flow-GRPO, DiffusionNFT and DiffusionART: $P/F$ is 3.8 for Flow-GRPO, 41.4 for NFT, and 128.6 for ART, while the aggregation retentions are similar. To see where a difference can arise, fix one state $s_i$ with nonzero output force $f_i=-\nabla_{v_\theta}\ell_i$. Its response rate is \[ \frac{\|J_i^\top f_i\|_2}{\|f_i\|_2} =\left\|\sum_{d=1}^{D}\frac{f_{i,d}}{\|f_i\|_2}\,\nabla_\theta v_{\theta,d}(s_i)\right\|_2 . \] 

Each output coordinate gets a "vote" in parameter space. The votes are vectors: they can cancel even when there is only one state, since there are $D$ coordinates for each force.  At the old policy, Flow-GRPO's velocity target differs from its prediction by a scaled isotropic Gaussian. \textbf{The exploration noise is independent across coordinates}, and the exploration noise corresponds to the output force. Advantage can scale or flip the whole force, but it cannot choose one coordinate's sign relative to another's. Coordinates that depend on the same parameters can therefore pull against each other, resulting in a "canceling" effect across the contribution of different coordinates. 

In contrast, for the endpoint-regression methods (such as DiffusionNFT and DiffusionART), \textbf{different coordinates of the guidance force are largely dependent}: NFT takes its guidance force directly from a sampled endpoint; ART builds the guidance force from reward--endpoint covariance. In both cases, the coordinates are correlated to carry information about the manifold of the endpoint distribution, in contrast with independent exploration kicks. Intuitively, their higher response is because these directions better match patterns the model can change together, and the "canceling" effect across force coordinates will be much weaker.

\subsection{Why can restoration and reference MSE have a high per-state response?}\label{app:anchor-response} 

Unlike a random exploration direction, \textbf{the pull toward an earlier model follows a displacement the model has already made}. At state $s_i$, a small parameter change $\Delta\theta$ moves the output by $d_i\approx J_i\Delta\theta$. The restoring force points along $-d_i$, so its response rate is $\|J_i^\top d_i\|_2/\|d_i\|_2$. Intuitively, $d_i$ is the result of gradient aggregation between samples, and the per-sample force with higher per-sample-response tends to have a larger share of the overall gradient. Consequently, the overall gradient tends to point to the output-space direction with high per-sample response. In other words, directions in which the output is more sensitive to parameter changes tend to contribute more to $d_i$. Pulling back along that displacement can therefore give a large parameter gradient per unit of output force, even before pulling-back gradients from different states are aggregated. The same intuition applies to the reference-MSE penalty: its anchor is fixed rather than recent.\par For a competing force such as KL, the tuning rule in \hyperlink{insight-match-gradients}{Section~\ref*{sec:kl-tuning}} is to match aggregate parameter-gradient norms, not output-force norms: a coefficient calibrated for Flow-GRPO need not give the same balance for NFT or ART. We claim that this property is unique to continuous-space policy optimization, as different continuous-space directions have totally different parameter sensitivity, resulting in diverse behavior of loss components.

\subsection{Additional Case Study: compare gradient rather than force strength}\label{app:art-nft-details} 
\begin{figure}[!htbp]
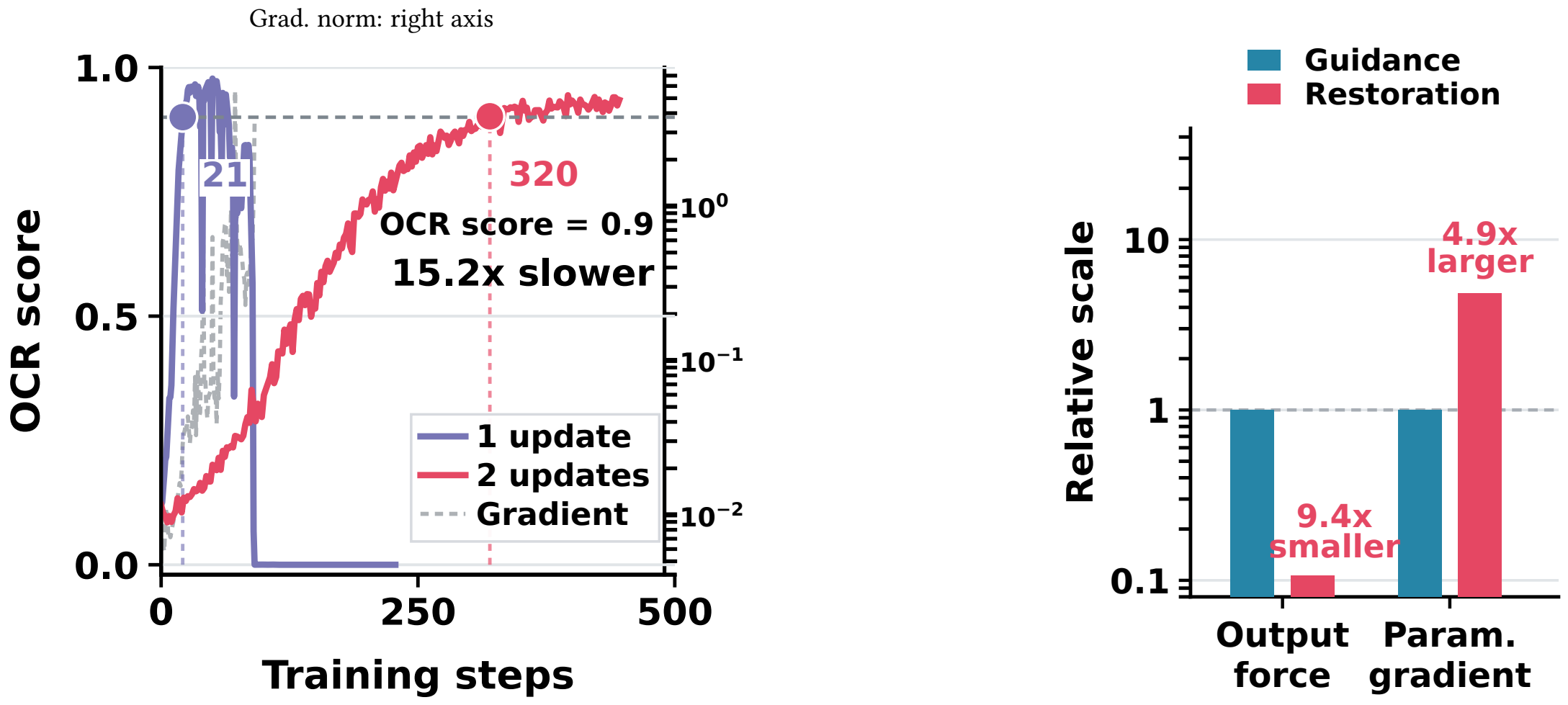
 \centering \begin{minipage}[b]{.48\linewidth}\centering {\scriptsize Grad. norm: right axis}\par\smallskip \includegraphics[height=61mm,viewport=0 17 118 121.99,clip]{blog_export/nft_arxiv_restoration_review_20261107.pdf}\\[2pt] \small\textbf{(A) One versus two updates} \end{minipage}\hfill \begin{minipage}[b]{.48\linewidth}\centering \includegraphics[height=64mm,viewport=225 19 312 138.24,clip]{blog_export/nft_arxiv_restoration_review_20261107.pdf}\\[2pt] \small\textbf{(B) Output-to-gradient reversal} \end{minipage} \caption{\textbf{A small output force can still matter for learning.} \textbf{A:} NFT reaches the same OCR threshold after 21 optimizer steps with one update per rollout and 320 steps with two updates per rollout (the second update is off-policy). Both panels are adapted from DiffusionART~\citep[Fig.~3a,c]{wan2026diffusionart}. \textbf{B:} Guidance and restoration in a second-update probe, with guidance set to one for each comparison.}\label{fig:restoration-ablation}\end{figure}

Output force alone makes restoration look too weak to matter. Yet in NFT without EMA ($\beta=1$), adding a second update delayed the first OCR score of $0.9$ from 21 to 320 optimizer steps ($15.2\times$, Figure~\ref{fig:restoration-ablation}A). The gradient probe shows why the output comparison is misleading: restoration had only about one ninth of guidance's output-force RMS, but nearly five times its aggregate parameter-gradient norm (panel B).   \FloatBarrier
\clearpage
\section{DiffusionART-Flash}\label{app:art-flash}
\subsection{Unlocking the efficiency: DiffusionART-Flash}
\begin{figure}[H]\centering
\includegraphics[trim=0 24bp 0 0,clip,width=1.0\linewidth]{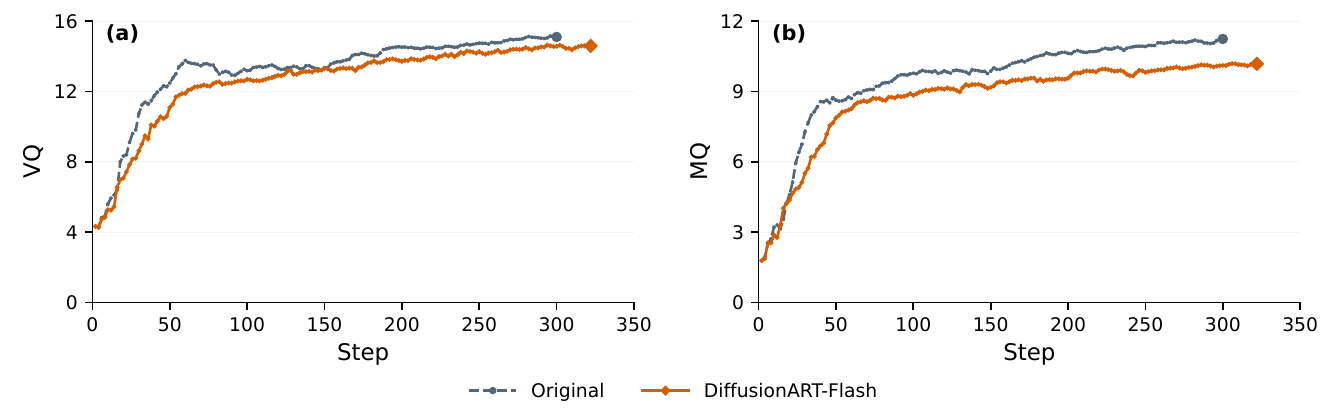}\par{\footnotesize\raisebox{-.15ex}{\includegraphics[trim=221bp 7bp 383bp 180bp,clip,height=1.45ex]{blog_export/art-flash-comparison.pdf}}\,DiffusionART (full traj)\qquad\raisebox{-.15ex}{\includegraphics[trim=305bp 7bp 300bp 180bp,clip,height=1.45ex]{blog_export/art-flash-comparison.pdf}}\,DiffusionART-Flash}\par
\caption{\textbf{Training two high-noise positions instead of all sixteen.} Raw HunyuanVideo training scores for visual quality (left) and motion quality (right), with equal reward weights. Both methods generate full trajectories. The horizontal axis is training step.}\label{fig:flash-hunyuan}
\end{figure}

Like Flow-GRPO-Fast (Section~\ref{sec:fast}), DiffusionART-Flash selects timesteps in the very high noise region for training.
\begingroup
\setlength{\intextsep}{5pt}
\setlength{\textfloatsep}{5pt}
\begin{algorithm}[H]
\caption{DiffusionART-Flash: one training iteration}\label{alg:art-flash}
\small
\begin{algorithmic}[1]
\Require High-noise positions $\mathcal H$, count $m$ (HunyuanVideo: $T=16$, $\mathcal H=\{0,1,2,3\}$, $m=2$).
\State \textbf{DiffusionART-Flash:} draw $m$ distinct positions $\mathcal W\subseteq\mathcal H$ uniformly; use the same draw for both updates.
\State Sample complete ODE trajectories with $v_\theta^{(0)}=v_\theta$. \hfill\textcolor{black!50}{\textbf{Rollout Stage}}
\Statex \hspace{\algorithmicindent}For each prompt $c$, score all $K$ endpoints; cache $s_{t_k}$ and $v_\theta^{(0)}(s_{t_k})$ for $k\in\mathcal W$.
\State Compute $G(c)$, the unit-RMS-normalized covariance of rewards and endpoints within prompt $c$.
\State Freeze $v_{\rm tgt}^{\rm ART}(s_{t_k})=v_\theta^{(0)}(s_{t_k})+G(c)$ at each selected state.
\Statex \leavevmode\leaders\hbox{\rule[0.5ex]{2pt}{0.3pt}\hskip2pt}\hfill\mbox{}
\State Split the rollout samples into two equal, disjoint minibatches. \hfill\textcolor{black!50}{\textbf{Training Stage}}
\For{each minibatch, with $B$ its sample--timestep pairs at $k\in\mathcal W$}
\State Recompute $w(s_t)$ at the current policy and take one gradient step on
\Statex \hspace{2\algorithmicindent}$\displaystyle \mathcal L(B;\theta)=\frac{1}{|B|}\sum_{s_t\in B}w(s_t)\,\operatorname{MSE}\!\left(v_\theta(s_t),v_{\rm tgt}^{\rm ART}(s_t)\right).$
\EndFor
\Statex See \citet{wan2026diffusionart} for the definition of $G(c)$ and the timestep weighting and mask in $w(s_t)$.
\end{algorithmic}
\end{algorithm}
\endgroup
Recall the LoRA gate experiment (Figure~\ref{fig:gate}): shared parameters can transmit gains to untrained timesteps. On HunyuanVideo (13B), DiffusionART-Flash processes eight times fewer sample--timestep pairs per update (2 versus 16, saving 8x cost at update stage), while training VQ and MQ follow trajectories comparable to full ART (Figure~\ref{fig:flash-hunyuan}).
\textbf{Discussion:} As we discussed in Section~\ref{sec:fast}, Flow-GRPO-Fast is sensitive to the training timestep selection, especially for video tasks, since the timestep-selection is designed to mitigate severe credit-assignment issue. In comparison, the force applied in each state is reward-improving \citep{wan2026diffusionart}, leaving no credit assignment issue. Thus, DiffusionART-Flash is not sensitive to the timestep selection, requiring no specific hyperparameter tuning.
\FloatBarrier

\clearpage
\subsection{DiffusionART-Flash on MiniMax-H3}
\label{app:h3-flash} 
\begin{figure}[!htbp]\centering \includegraphics[width=.97\linewidth]{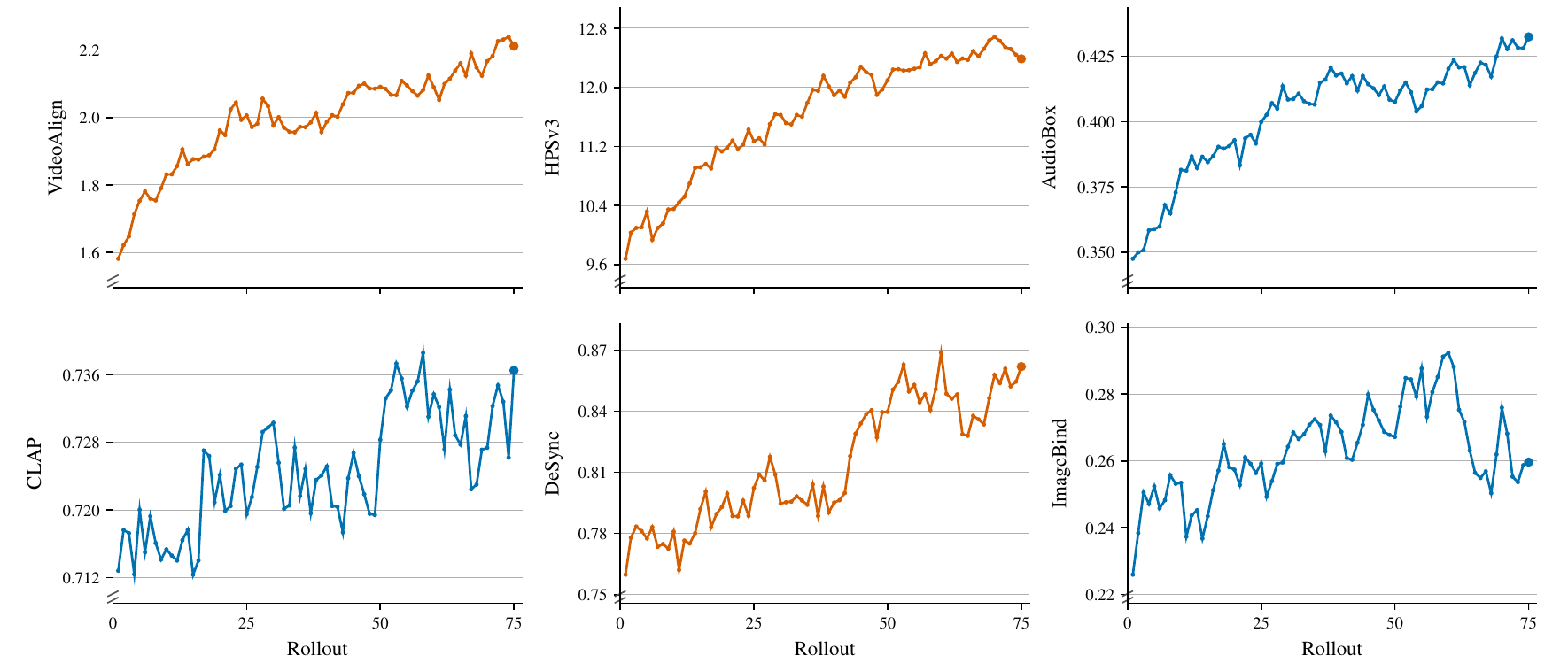} \caption{\textbf{MiniMax-H3 training rewards.} All six scores are shown before prompt-group normalization for the same training run. \href{https://github.com/vanzll/DiffusionART\#minimax-h3}{Recipe and original curves}.}\label{fig:h3-flash-rewards}
\end{figure}

We fine-tune all parameters of MiniMax-H3 on six audio and video rewards (Figure~\ref{fig:h3-flash-rewards}). Each rollout uses 32 prompts and eight clips per prompt. We generate at 480p ($864\times480$), with 124 frames at 24 fps (about five seconds) and 10 ODE denoising steps.  \paragraph{Timestep selection.} In our video comparisons, DiffusionART-Flash required much less timestep-selection tuning than Flow-GRPO-Fast. A simple choice is to train on just one or two steps at the highest noise levels: even the first step alone maintained convergence speed and stability in our comparison. For MiniMax-H3, we use two steps per stream. On each rollout, we sample two of the first four video steps ($\sigma\in[0.966,1]$) and two of the first three audio steps ($\sigma\in[0.923,1]$), independently and without replacement. Each stream contributes loss only at its selected steps; the two losses are averaged equally.  \paragraph{Rewards and updates.} We use VideoAlign~\citep{liu2025videoalign} and HPSv3~\citep{ma2025hpsv3} for video, AudioBox~\citep{tjandra2025audiobox} and CLAP~\citep{elizalde2022clap} for audio, and DeSync~\citep{sharma2026metrics} and ImageBind~\citep{girdhar2023imagebind} for both streams. We center each reward and divide it by its own standard deviation across the eight clips for the same prompt. The standardized scores enter the two ART covariance targets with the following weights: \begin{align*} R_{\rm video} &= \mathrm{VideoAlign}+1.5\,\mathrm{HPSv3}+\mathrm{DeSync}+0.5\,\mathrm{ImageBind},\\ R_{\rm audio} &= 0.5\,\mathrm{AudioBox}+\mathrm{CLAP}+\mathrm{DeSync}+0.5\,\mathrm{ImageBind}. \end{align*} We compute guidance from all eight clips, freeze it, and take two updates on disjoint groups of four clips per prompt. We use AdamW with learning rate $10^{-5}$ and a frozen-reference velocity MSE coefficient of $10^{-3}$.  